\RequirePackage{fix-cm}
\documentclass[]{fairmeta}

\usepackage{amsmath}
\usepackage{amssymb}
\usepackage{array}
\usepackage{tabularx}
\usepackage{colortbl}
\usepackage{algorithm}
\usepackage{algpseudocode}
\usepackage{pifont}
\titleformat*{\paragraph}{\bfseries}

\makeatletter
\setcitestyle{numbers,square,comma}
\def\NAT@sort{\@ne}
\def\NAT@cmprs{\@ne}
\makeatother

\newcommand{\methodname}{DominoPlanner}
\newcommand{\benchmarkname}{DominoChainBench}
\newcommand{\datasetname}{DominoPlanner-100K}

\newcommand{\harnessname}{PhyHarness}
\newcommand{\sftname}{PairSFT}
\newcommand{\rlname}{LazyRL}

\definecolor{dcpanel}{HTML}{E8EFF8}
\definecolor{gaingreen}{RGB}{31,122,74}

\newcommand{\cmark}{\ding{51}}
\newcommand{\xmark}{\textcolor{gray}{\ding{55}}}
\providecommand{\best}[1]{\textbf{#1}}
\providecommand{\second}[1]{\underline{#1}}
\providecommand{\gain}[1]{{\color{gaingreen}\fontsize{4.8}{5}\selectfont+#1}}

\title{\methodname{}: Making Physical Dynamics Programmable in Video Generation}

\institution{ur}{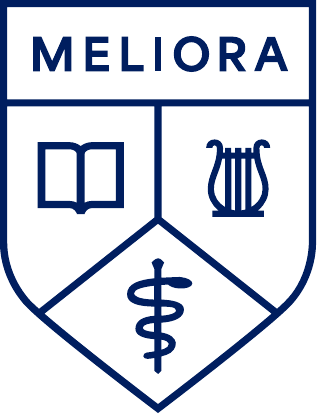}{0.7em}
\institution{msl}{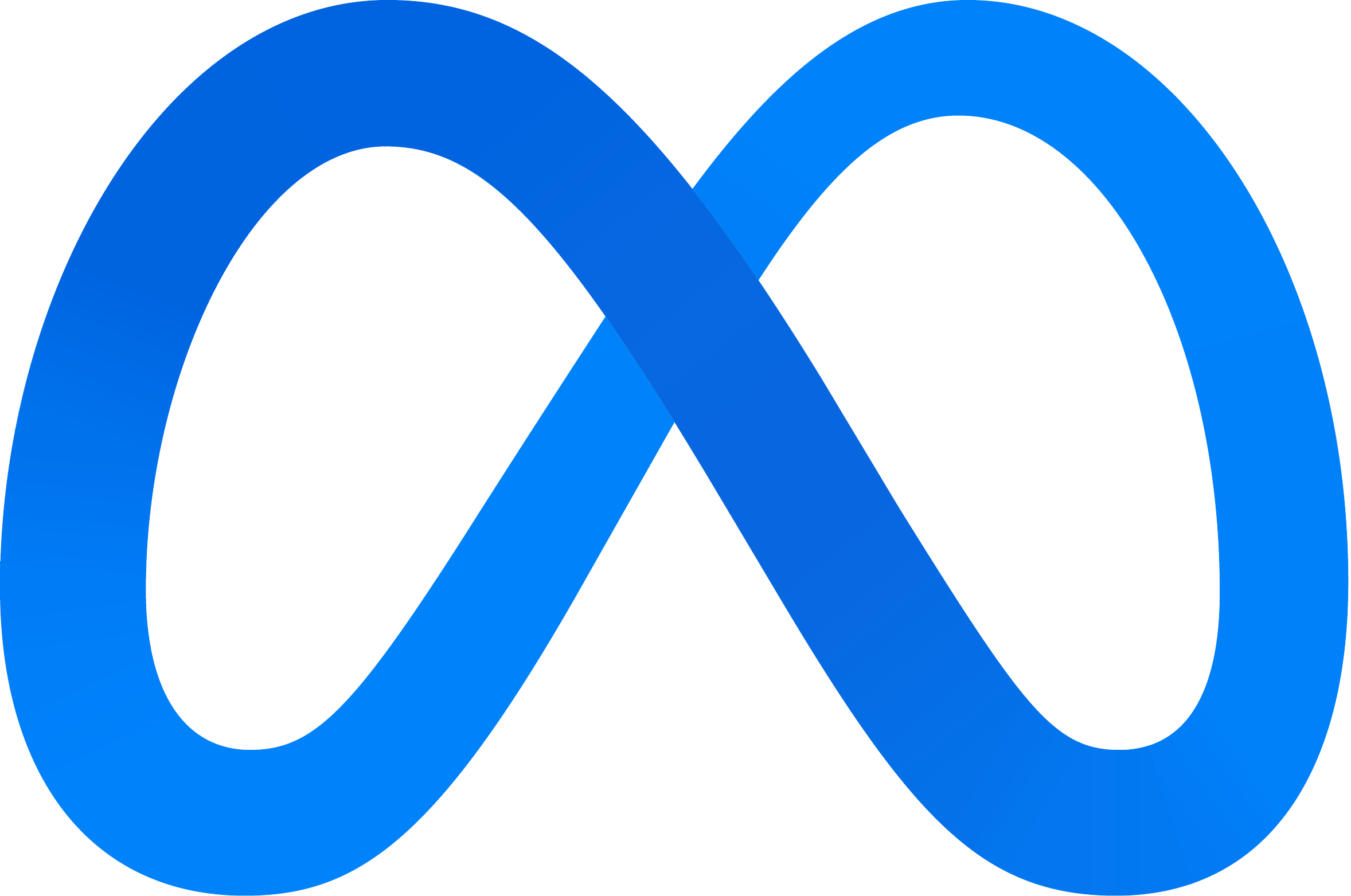}{0.4em}
\institution{meta}{assets/instmeta.pdf}{0.4em}
\institution{usc}{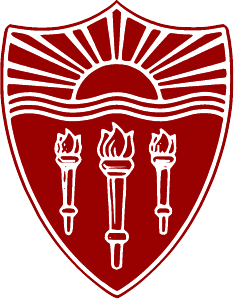}{0.7em}
\institution{umd}{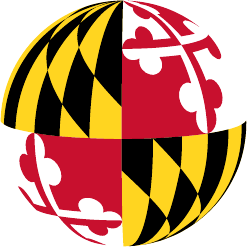}{0.6em}
\institution{ucf}{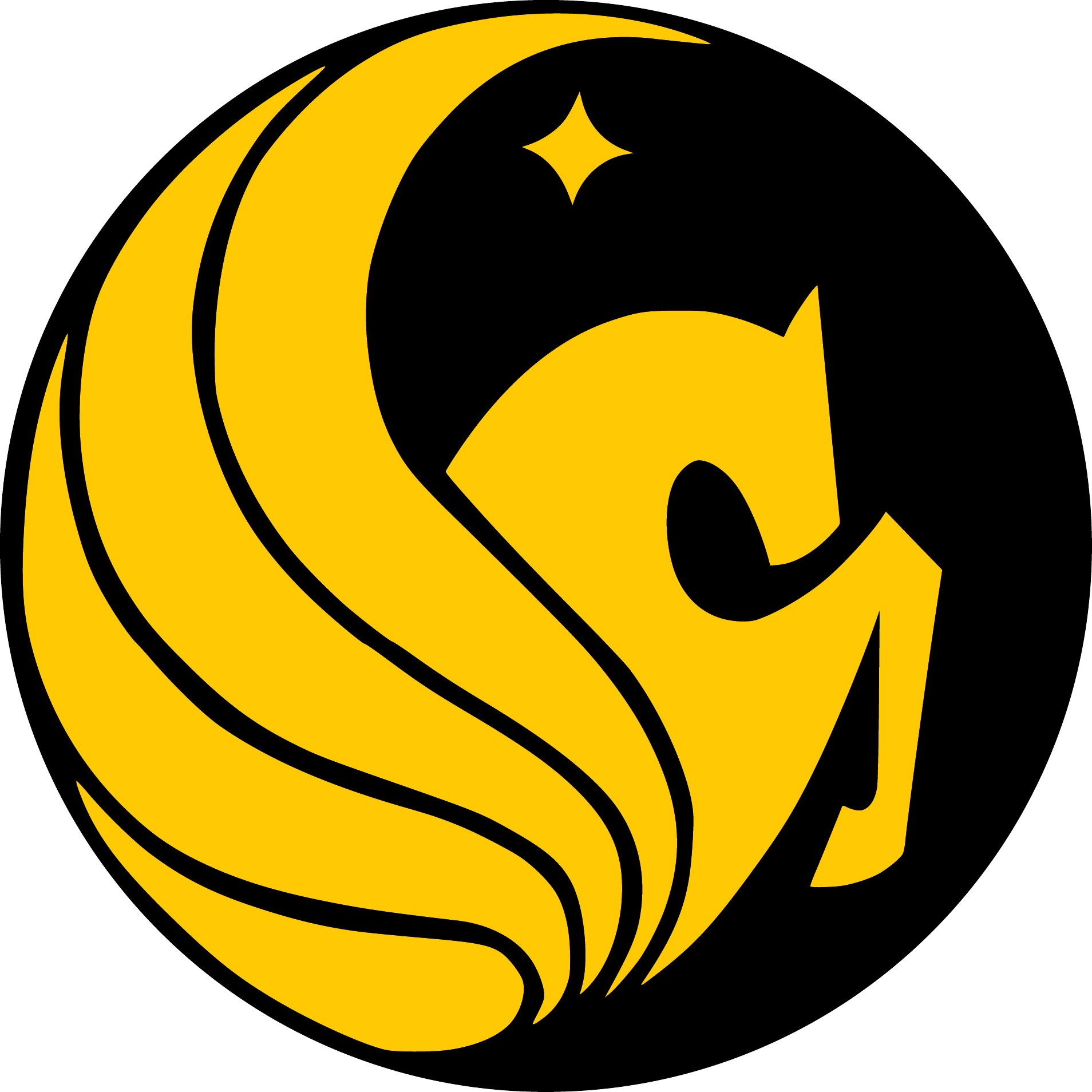}{0.6em}

\author[*,msl,ur]{Jinfa Huang}
\author[msl]{Yusheng Xie}
\author[usc]{Yipeng Gao}
\author[msl]{Junzhe Sun}
\author[umd]{Tianyi Xiong}
\author[umd]{Chenxi Liu}
\author[meta]{Tan Wang}
\author[meta]{Quanzeng You}
\author[meta,ucf]{Mubarak Shah}
\author[msl]{Ali Thabet}
\author[ur]{Jiebo Luo}

\affiliation[msl]{Meta Superintelligence Labs}
\affiliation[ur]{University of Rochester}
\affiliation[usc]{University of Southern California}
\affiliation[umd]{University of Maryland, College Park}
\affiliation[meta]{Meta}
\affiliation[ucf]{University of Central Florida}

\contribution[*]{Work done during an internship at Meta Superintelligence Labs}

\abstract{Physically grounded video generation aims to synthesize visually realistic videos that faithfully obey physical laws. 
While existing approaches offer effective control over appearance and coarse motion, they struggle to model complex physical interactions and their underlying causal dependencies. 
To address this deficiency, we propose \textbf{DominoPlanner}, a framework that learns to compose code 
tools into physically grounded, executable plans, explicitly computing interactions and coordinating dependent events prior to video synthesis. 
To turn these symbolic plans into reliable generator inputs, we introduce \textbf{PhyHarness} to execute each plan and verify it against event specifications. It then routes the resulting numerical, structural, and appearance controls into frozen video generators across diverse conditioning modes.
Training a planner to produce the verifiable plans requires supervision over tool execution.
Therefore, we curate DominoPlanner-100K, a dataset of verified code tool trajectories and routing decisions.
With it, we employ supervised finetuning to bootstrap tool composition and reinforcement learning to further refine decisions via solver feedback and selective video rollouts. 

Extensive experiments on PhyGenBench, VideoPhy-2, and the VBench-2.0 physics suite demonstrate consistent improvements across diverse general video generation backbones. 
To further evaluate cascading causal interactions beyond single events, we propose \textbf{DominoChainBench}, a benchmark of multistage event chains on which our method achieves substantial gains in causal consistency.
In essence, physical reasoning becomes a policy over executable controls, shifting causal dynamics from implicit pixel prediction to verifiable code execution.
}

\metadata[Project Page]{\url{https://infaaa.github.io/DominoPlanner}}

\begin{document}

\maketitle
\addtocontents{toc}{\protect\setcounter{tocdepth}{-1}}

\begin{figure}[h!]
\centering
\includegraphics[width=0.9\linewidth]{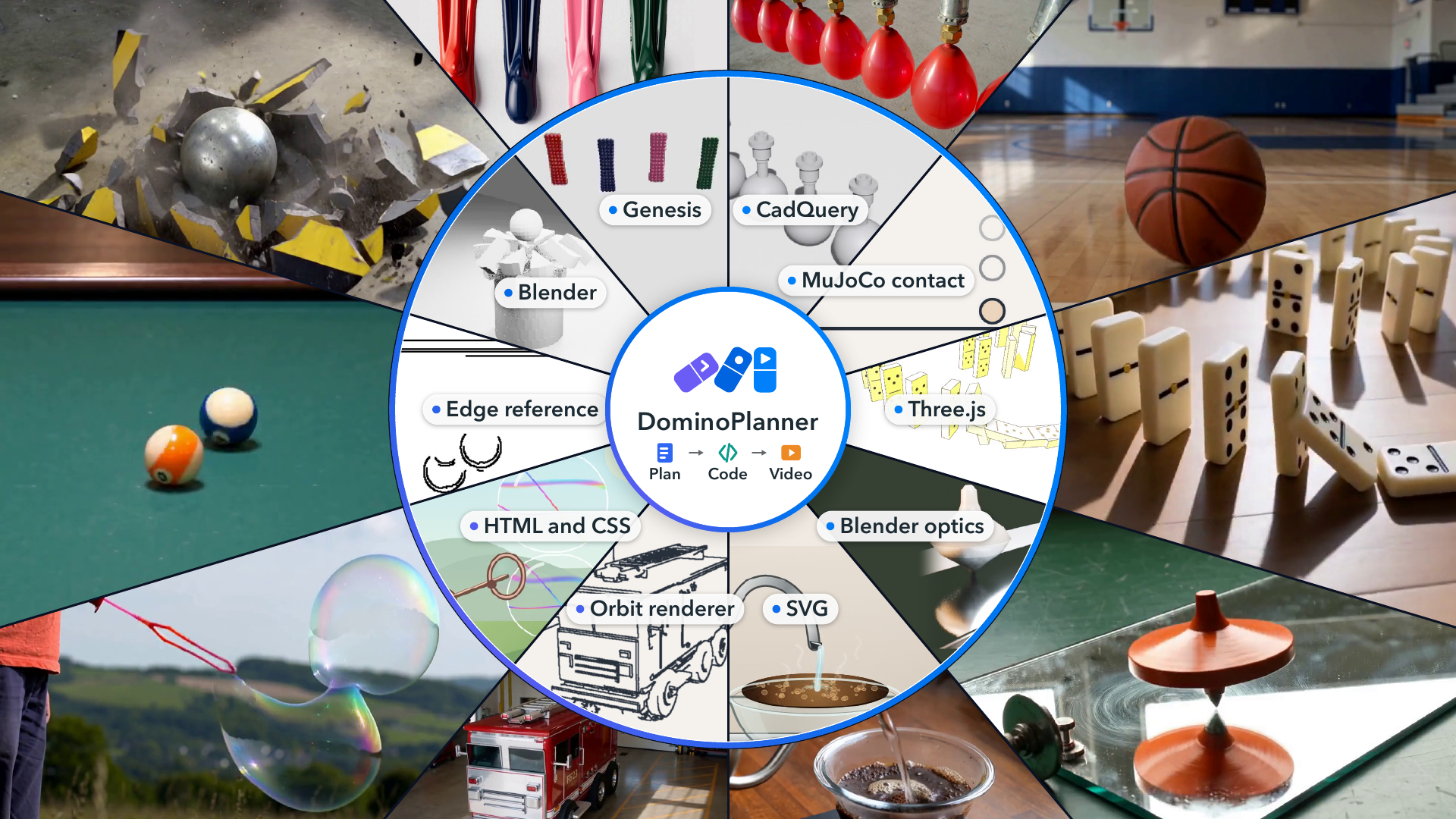}
\caption{\textbf{\methodname{} computes physical dynamics with code tools and lets the video generator supply appearance.} Each wedge pairs the draft of one tool or reference treatment (inner ring) with the generated frame of the same case (outer ring), and the tools cover contact, geometry, fluids, optics, layout, and multiview structure.}
\label{fig:teaser}
\end{figure}

\section{Introduction}
\label{section:intro}
\nopagebreak
\begin{quote}\centering\small\itshape
The evolution of a process is directed\\
by a pattern of rules called a program.
\par\vspace{2pt}\normalfont\raggedleft
--- Harold Abelson and Gerald Jay Sussman (1985)~\cite{abelson1985sicp}
\end{quote}
\nopagebreak

Controllable physical dynamics in video generation require coordinated motion, object contact, and mechanical response.
A single request can chain several events: a spinning top rolls into a notch, a cube slides into another notch, and only when both are in place does a spring flag flip up, knocking over a toy soldier.
Video generators can render convincing motion, while programs compute exact contact times and the order of dependent events.
Code tools (e.g., physics solvers, renderers, and geometry kernels) compute these quantities across rigid bodies, fluids, optics, and layout (Figure~\ref{fig:teaser}).
The question is how a video generator can benefit from such exact computation without losing the realism it already provides.

\begin{figure}[t]
\centering
\includegraphics[width=\linewidth]{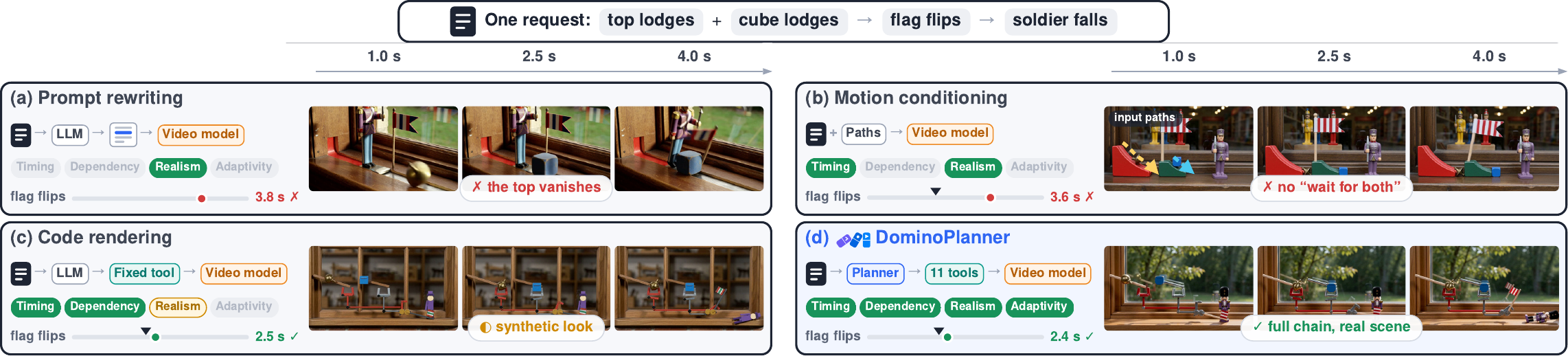}
\caption{\textbf{Controllable physical dynamics need four properties, and only \methodname{} provides all of them.} Green tags mark provided properties and amber tags mark partial ones. (a) A language model rewrites the prompt~\cite{phyt2v}. (b) The prompt and motion paths jointly condition the generator~\cite{tora,motionprompting}. (c) A prompted coding agent writes a renderer whose output conditions the generator~\cite{gpt4motion,videococo}. (d) \methodname{} decides for each request what to compute and which code tools to use. Bars show when the flag flips, which should follow after both conditions hold (triangles).}
\label{fig:motivation}
\end{figure}

Existing physical controls fall into three groups (Figure~\ref{fig:motivation}). First, a language model can rewrite the prompt~\cite{phyt2v}, but timing and 
dependencies remain with the generator.
Second, motion conditioning follows specified trajectories~\cite{tora,motionprompting}, but requires the motion in advance and cannot guarantee that one event waits for another.
Third, coding agents using a single tool~\cite{gpt4motion,videococo} always use code and condition generation on synthetic drafts whose appearance carries over into the video.
Controllable physical dynamics require four properties: exact \textit{timing}, event \textit{dependencies}, a \textit{realistic} look, and \textit{adaptivity} in deciding what to compute for each request.
These methods do not jointly learn both (a) the \textit{computation decision}, what to compute under which constraints, and (b) the \textit{visual delivery}, how a computed result conditions a frozen generator.

We study these two decisions and make three observations that shape our design.%
First, a conditioned video inherits the dynamics of its reference, which means computation helps only when its result reaches the generator through a control channel that preserves what is computed.
Second, since video improvement depends on how the request, computation, and generator interact, supervision must be based on measured video outcomes.
Third, a complete rollout spans program synthesis, execution, rendering, and video generation, making it prohibitively costly to score every rollout during policy updates.
Based on these observations, we propose \textbf{\methodname{}}, a planner built on a single principle: \textit{compute what can be computed and generate what must be generated.}
It decides what to compute, assigns subtasks and tools to a fixed coder, writes a checkable specification of expected events, and selects the handoff channel. The execution pipeline \textbf{\harnessname{}} preserves the planned route, specification, and channels during program repair, verifies computed outputs against the specification, and hands numbers to the caption, structure to a reference video, and appearance to a photorealistic first frame. Supervised finetuning (\sftname{}) trains the planner on paired outcomes, labeling a tool path only when it measurably beats direct generation on paired requests of the same family.
Reinforcement learning (\rlname{}) then refines the policy, checking every plan with a fast solver, submitting one quarter of the plans for video generation, and using returned video scores in later updates.

To measure whether each physical link in a chain survives in video, we introduce \benchmarkname{}, with 84 tasks in 42 normal and counterfactual pairs across four causal topologies and three causal conditions, scoring each causal link with measurement questions.
By learning when computation helps and which control preserves it, \methodname{} raises the causal chain score from 0.09 to 0.33 on LTX-2.5 and from 0.02 to 0.30 on Wan2.1-VACE-1.3B, and gains up to 0.18 on PhyGenBench and 0.23 on VBench-2.0 Physics.

This paper makes three contributions toward programmable physical dynamics in video generation:
\begin{itemize}
    \item We propose \textbf{DominoPlanner}, a planner trained on DominoPlanner-100K with \sftname{} and \rlname{} that decides what to compute, composes code tools, and selects faithful visual delivery channels.
    \item We build \textbf{PhyHarness} on eleven code tools to execute, verify, and repair programs without altering planner decisions, routing numerical, structural, and appearance controls into frozen generators.
    \item We introduce \textbf{DominoChainBench} for multistage causal chains, on which \methodname{} raises the causal chain score by 3.7$\times$ to 15$\times$ over direct generation with the same generator, alongside consistent gains on PhyGenBench, VideoPhy-2, and VBench-2.0 Physics across three frozen video generators.
\end{itemize}

\section{Related Work}
\label{section:related_work}

\paragraph{Physical Dynamics in Video Generation.}
Video generators produce convincing motion~\cite{make_a_video,ho2022imagen,svd,videopoet,sora,moviegen,hunyuan,cogvideox,wan2025,hacohen2025ltx2}, and world models simulate interactive environments~\cite{GameNGen,cosmos}, yet physical laws remain hard to learn from data alone~\cite{kang2024far}.
Simulation drives generation: PhysGen~\cite{physgen} simulates rigid bodies from an image, PhysAnimator~\cite{physanimator} warps sketches with simulated deformation, and PSIVG~\cite{psivg} follows simulated scene trajectories. Other methods condition generation on forces or physical parameters~\cite{forceprompting,physctrl,newtongen}.
Preference optimization~\cite{videodpo,flowdpo,densedpo,phygdpo,rdpo,physhpo}, representation alignment~\cite{videorepa,prophy}, physics post training~\cite{pisa,phantom}, and world model rewards~\cite{wmreward} improve physical consistency, while spatial conditions~\cite{zhang2023adding,cosmos-transfer}, camera paths~\cite{cameractrl}, and point tracks~\cite{tora,motionprompting,motionctrl} control where objects move.
Benchmarks test physical commonsense and specific laws on phenomena that each unfold in one stage, with one rating for each video~\cite{videophy,videophy2,phygenbench,vbench2,phyground}.
Unlike these methods, \methodname{} computes dynamics per request for frozen generators without preset paths, and \benchmarkname{} pairs multistage causal chains with counterfactual twins.

\paragraph{Reasoning for Video Generation.}
Chain of thought~\cite{cot} elicits intermediate steps before generation, LayoutGPT~\cite{layoutgpt} plans layouts, and InterleaveThinker~\cite{interleavethinker} trains a planner, generator, and critic with RL.
For physical video, DiffPhy (Think Before You Diffuse)~\cite{diffphy} uses physical reasoning to finetune a video diffusion model.
PhyT2V~\cite{phyt2v} refines the prompt iteratively, Chain-of-Events~\cite{chainofevents} links events through scene graphs and keyframes, HiPhy~\cite{hiphy} aligns a text reasoning policy across physical principles, and other planners produce trajectories, keyframes, state graphs, or event chains~\cite{vlipp,physplan,cect,phyevolve}.
Instead of conditioning on unverified reasoning, \methodname{} executes solver programs, verifies event invariants, and routes controls to a frozen generator, ensuring every computed number in the caption comes from a checked program.

\paragraph{Code Agents for Video Generation.}
Code agents~\cite{codeact,sweagent} expose executable state.
GPT4Motion~\cite{gpt4motion} scripts Blender physics without training, MoReGen~\cite{moregen} generates simulation code, and VideoCoCo~\cite{videococo} trains an editor for Blender drafts.
PhysAgent~\cite{physagent} evaluates and revises event programs, while World Narrative Model~\cite{worldnarrativemodel} repairs Blender programs with visual feedback.
Code world models~\cite{worldcoder,gifmcts} render scene programs~\cite{codeworldmodel,rcwm,programmablewm,coder}, while visual harnesses orchestrate renderers~\cite{coco,genclaw}.
Concurrent MaLiang-Harness~\cite{maliangharness} revises programs across rendering backends using visual feedback.
Most methods prompt the coder~\cite{gpt4motion,videococo,physagent,rcwm}.
NEWTON~\cite{newton} learns through repeated generation and verification, while VideoGen-Agent~\cite{videogenagent} uses a reward for each video.
Unlike these code agents, \methodname{} learns tool routing and visual delivery from paired outcomes and lazy solver rollouts on frozen backbones.

\section{\methodname{}}
\label{section:model}
\begin{figure*}[t]
\centering
\includegraphics[width=\linewidth]{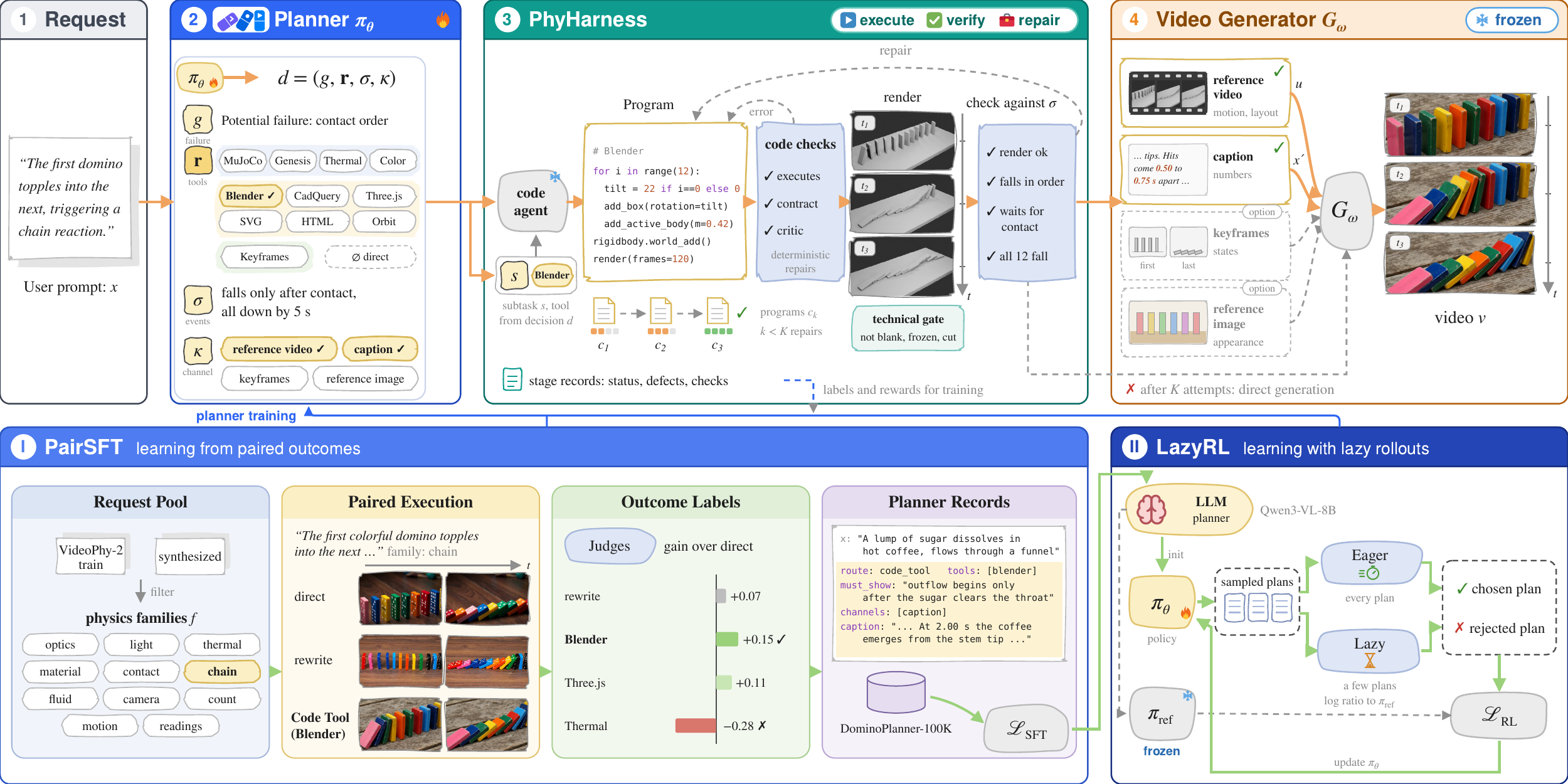}
\caption{\textbf{\methodname{} decides what to compute, and \harnessname{} runs the chosen route to produce controls for frozen video generators.} Given request $x$, planner $\pi_\theta$ outputs $d=(g,\mathbf{r},\sigma,\kappa)$, where route $\mathbf{r}$ picks code tools or the empty route and $\kappa$ selects control channels. \harnessname{} dry runs programs with deterministic backend fixes, verifies evidence $z$ against $\sigma$, repairs failed checks, and falls back to direct generation from the planner caption if repairs fail. The operator $\mathcal{C}_\kappa(x,z)$ prepares the caption and visual controls selected by the planner for generator $G_\omega$. (I) \sftname{} assigns each request family the admissible path with the largest positive measured gain over direct generation, or the empty route if none qualifies. (II) \rlname{} verifies every plan with a solver and submits one quarter for video generation, using returned scores alongside eager pairs to update the planner from \sftname{} while keeping the coder and generator frozen.}
\label{fig:pixelcoder_overview}
\end{figure*}

\subsection{Learning Executable Physical Plans}

\paragraph{Plan Structure.}

A request $x$ specifies objects, physical events, and constraints on their timing and causal dependencies, e.g., a domino falls only after contact with its predecessor (Figure~\ref{fig:pixelcoder_overview}).
The planner $\pi_\theta$ first predicts what the generator will likely get wrong, then composes tools, writes a specification of the required events and invariants, and selects the handoff control channels to the generator:
\begin{equation}
    d=(g,\ \mathbf{r},\ \sigma,\ \kappa)\sim\pi_\theta(\cdot\mid x),
    \label{eq:pixelcoder_decision}
\end{equation}
Here $d$ is the decision, $\theta$ denotes planner parameters, and $g$ is the anticipated generator failure.
The route $\mathbf{r}=(r_1,\ldots,r_H)$ composes $H$ ordered tools with subtask $s_h$ for tool $r_h$, $\sigma$ is the event specification, and $\kappa$ selects the planner caption, an enhanced caption that the planner writes for the request, plus optional visual controls from a reference video, keyframes, and a reference image.
If $\mathbf{r}$ is empty, no tool runs and the generator receives the planner caption alone.
The planner decides once, and each tool returns its result to \harnessname{} rather than to the planner.

\paragraph{Code and Feedback Tool Sets.}
The eleven code tools fall into three groups (Appendix~\ref{app:method}).
Physics simulators and solvers (MuJoCo contact, Genesis, and thermal and color solvers) compute contact, rigid body, fluid, and granular dynamics, phase changes, and color mixing.
Six scene programs build exact geometry and visual evidence: Blender renders rigid body scenes, optics, and camera paths, CadQuery builds exact geometry, Three.js schedules event times, SVG and Canvas draw 2D layouts and counts, HTML and CSS render interfaces and text, and an orbit renderer covers multiview geometry.
For keyframes, Qwen-Image draws the first frame and Qwen-Image-Edit-2511 edits it to produce the last frame, fixing clip endpoints. A vision language model, GPT-5.6, critiques rendered evidence against the request and event specification.

\paragraph{Handoff to the Generator.}
The fixed coder implements the subtasks assigned by $d$ as programs $c$ using the selected tools $\mathbf{r}$. Execution and rendering produce evidence $z=\mathcal{E}_{\mathbf{r}}(c)$, which PhyHarness verifies against $\sigma$. The handoff operator converts verified evidence into a caption $x'$ and visual controls $u$, $(x',u)=\mathcal{C}_{\kappa}(x,z)$. The generator produces the video $v\sim G_{\omega}(\cdot\mid x',u)$, and its weights $\omega$ stay frozen in training and inference.

\subsection{\harnessname{}: Executing Verified Handoffs}
\label{sec:harness}
\harnessname{} is the runtime in which the planner acts (Appendix~\ref{app:method}).
Since generators have strong appearance priors but weak timing and causal priors, while programs are exact but synthetic, \harnessname{} turns each decision into checkable evidence and hands it over through the channel that best preserves it.

\paragraph{Decision Preserving Execution.}
\harnessname{} executes the decision $d$ of Eq.~\eqref{eq:pixelcoder_decision} without altering it.
It may repair, rewrite, or reject a program, but it never changes $\mathbf{r}$, $\sigma$, or $\kappa$. Every reward used by \sftname{} and \rlname{} reflects a decision of $\pi_\theta$.
Deterministic repairs absorb backend drift, and the executability guard routes a decision without verified evidence to direct generation from the planner caption. Every benchmark score keeps its full denominator over all requests, scoring any fallback request on its direct generation video.

\paragraph{Verified Physical Evidence.}
Trusting solver measurements over language model judgments, \harnessname{} runs checks in order of cost: a contract check and a deterministic code critic at the code level, a technical gate against blank, frozen, or truncated renders at the render level, and physics verification at the end. The code critic checks source code before execution. \harnessname{} then assesses rendered evidence $z$ against the set $\mathcal{Q}$ of requirements $q$ in $\sigma$, such as event order and contact before response, scoring the fraction met:
\begin{equation}
    \mathrm{chk}(z;\mathcal{Q})=\frac{1}{|\mathcal{Q}|}\sum_{q\in\mathcal{Q}}\mathbf{1}\big[q(z)\big].
    \label{eq:chk}
\end{equation}
This solver criterion also supplies the physics reward in \rlname{} (Section~\ref{sec:lazyrl}), and an unverified number never enters a caption.
For chain programs, \harnessname{} tests exported event onsets against the order, delay, and merge rules, and also measures when each subject starts moving in the rendered frames.
A GPT-5.6 critic also scores six frames of each render against the request and $\sigma$ for subject, layout, event match, and plausibility, and returns each defect that would mislead the generator with one fix~\cite{xiong2025llava,xiong2026phycritic,xiong2026rubrics}.
Each failed check or critic finding returns an observation $o_k$ naming the stage and defect, and the coder revises the program as $c_{k+1}=\mathrm{Coder}(s,c_k,o_k)$ for $k<K$, where $s$ is the subtask and $K=3$ bounds total program attempts (up to two revisions).
A revision is accepted only when it passes more checks than the current program.

\paragraph{Handoff per Channel.}
\harnessname{} prepares the caption and the visual controls selected by the planner.
Verified values such as contact times and rebound heights enter the caption, which closes with a physics paragraph stating the cause, the governing law, and the verified outcome.
For spatial motion and layout, an edge reference strips shading from the reference video and passes through a layout control adapter.
Endpoint keyframes fix the initial and final states, and a reference image pinned as the first frame sets appearance.
The planner activates the channels each request needs, text for scalar laws and edges for spatial chains, and the physics of the render reaches the generator while most of its synthetic look stays behind.

\paragraph{Stage Records.}
\harnessname{} records execution outcomes, stage status, defects, and verification results for \sftname{} and rendered \rlname{} plans, while \rlname{} computes eager validity and solver terms directly from each sampled decision.
Data construction, RL, and inference run the same \harnessname{}, ensuring that the planner trains under the same runtime conditions and checks that it meets at test time.

\subsection{\sftname{}: Learning from Paired Outcomes}
\label{sec:pairsft}
\datasetname{} pairs requests from sources outside the benchmarks with planner decisions labeled by measured path effects (Appendix~\ref{app:data}).
Its 11 request families each test one physical process: scene optics, optical phenomena, heat and phase change, material and color change, rigid contact, causal chains, fluids and deformable media, camera motion, count and layout, human motion, and readouts.
For each family $f$ with requests $\mathcal{X}_f$ and each of its candidate paths $p=(\mathbf{r},\kappa)$, 34 in total, we execute $p$ and direct generation on the same requests and seeds and estimate the effect of the path on the family (Appendix~\ref{app:pairsft}):
\begin{equation}
    \Delta_f(p)=\mathbb{E}_{x\in\mathcal{X}_f}\big[\,Y(v_p(x))-Y(v_{\mathrm{dir}}(x))\,\big],
    \label{eq:pixelcoder_label}
\end{equation}
where $v_p(x)$ and $v_{\mathrm{dir}}(x)$ are the videos of path $p$ and direct generation for $x$ under a shared seed. The outcome score $Y(v)$ averages a Qwen2.5-VL-7B-Instruct video score and the programmatic check of the family, where the video score covers the end state, event order, and realism with a penalty for cuts.
For each family $f$, \sftname{} selects as its default the candidate path with the largest positive mean gain $\Delta_f(p)$ among paths with at least 15 paired requests whose paired 95\% interval shows no degradation over direct generation, and assigns the empty route when no path qualifies (Appendix~\ref{app:pairsft}).
Let each record $(x,y,m)\in\mathcal{D}_{\mathrm{SFT}}$ contain a request $x$, a serialized target $y$, and a binary mask $m$ over the planner tokens of target $y$, indexed by $j$:
\begin{equation}
    \mathcal{L}_{\mathrm{SFT}}(\theta)
    =-\mathbb{E}_{\mathcal{D}_{\mathrm{SFT}}}
      \sum_j m_j\log \pi_\theta(y_j\mid x,y_{<j}).
    \label{eq:pixelcoder_sft}
\end{equation}
The mask excludes coder outputs, ensuring the planner learns decomposition, tool composition, and handoff selection rather than the programs that the fixed GPT-5.6 coder writes for each tool.

\subsection{\rlname{}: Learning with Lazy Rollouts}
\label{sec:lazyrl}
RL refines the \sftname{} planner on sampled decisions $d\sim\pi_\theta(\cdot\mid x)$, yet the five rollout stage medians before judging sum to 474.6\,s (about 475\,s, half in generation), against 0.5\,s for a solver check (Appendix~\ref{app:lazyrl}). Scoring every rollout is prohibitive, and asynchronous rollouts return after the policy changes.
\rlname{} draws eight plans per request, verifies every plan with a solver, and defers video generation to a quarter of the plans.

\paragraph{Eager Verification.}
A physics solver executes the specification $\sigma$ without the coder or the route, and $\rho_{\mathrm{sol}}(x,\sigma)=\mathrm{chk}\big(\mathrm{Sim}(\sigma);\mathcal{V}_x\big)$ applies Eq.~\eqref{eq:chk} to its output on the physical requirements $\mathcal{V}_x$ of each RL prompt.
A pair term $\rho_{\mathrm{pair}}=\Delta_f(\mathbf{r},\kappa)$ reads from Eq.~\eqref{eq:pixelcoder_label} how the route $\mathbf{r}$ and channels $\kappa$ fared against direct generation, and a validity term $\rho_{\mathrm{dec}}$ checks that the decision parses into executable fields.
Each sampled plan receives the eager reward as a weighted sum: $\rho_{\mathrm{now}}=w_{\mathrm{dec}}\rho_{\mathrm{dec}}+w_{\mathrm{sol}}\rho_{\mathrm{sol}}+w_{\mathrm{pair}}\rho_{\mathrm{pair}}$.

\paragraph{Lazy Rendering.}
For each request, \rlname{} submits the greedy plan and one sampled plan (one quarter of the eight plans) for rendering through \harnessname{} and the frozen generator without stalling updates.
Qwen2.5-VL-7B-Instruct scores each returned video for end state, event order, realism, and cuts to give the lazy reward $\rho_{\mathrm{vid}}$.
\rlname{} forms two separate pair streams per request: eager pairs rank plans by $\rho_{\mathrm{now}}$, and when both videos return, a separate video pair ranks the two rendered plans by $\rho_{\mathrm{vid}}$.

\paragraph{Optimization.}
\rlname{} aligns tool routing with delayed video rewards through a paired preference loss~\cite{dpo}:
\begin{equation}
    \begin{aligned}
        \mathcal{L}_{\mathrm{RL}}&=-\mathbb{E}\big[\log\varsigma\big(\ell(d^{+})-\ell(d^{-})\big)\big],\\
        \ell(d)&=\beta\log\frac{\pi_\theta(d\mid x)}{\pi_{\mathrm{ref}}(d\mid x)},
    \end{aligned}
    \label{eq:rl_loss}
\end{equation}
over chosen $d^{+}$ and rejected $d^{-}$ for one request, with \sftname{} as $\pi_{\mathrm{ref}}$, logistic $\varsigma$, and scale $\beta$ (Appendix~\ref{app:lazyrl}). At inference, unverified plans fall back to direct generation from the planner caption, and no rule overrides the planner.

\section{\benchmarkname{}}
\label{sec:pixelchainbench}
\begin{figure}[t]
\centering
\includegraphics[width=\linewidth]{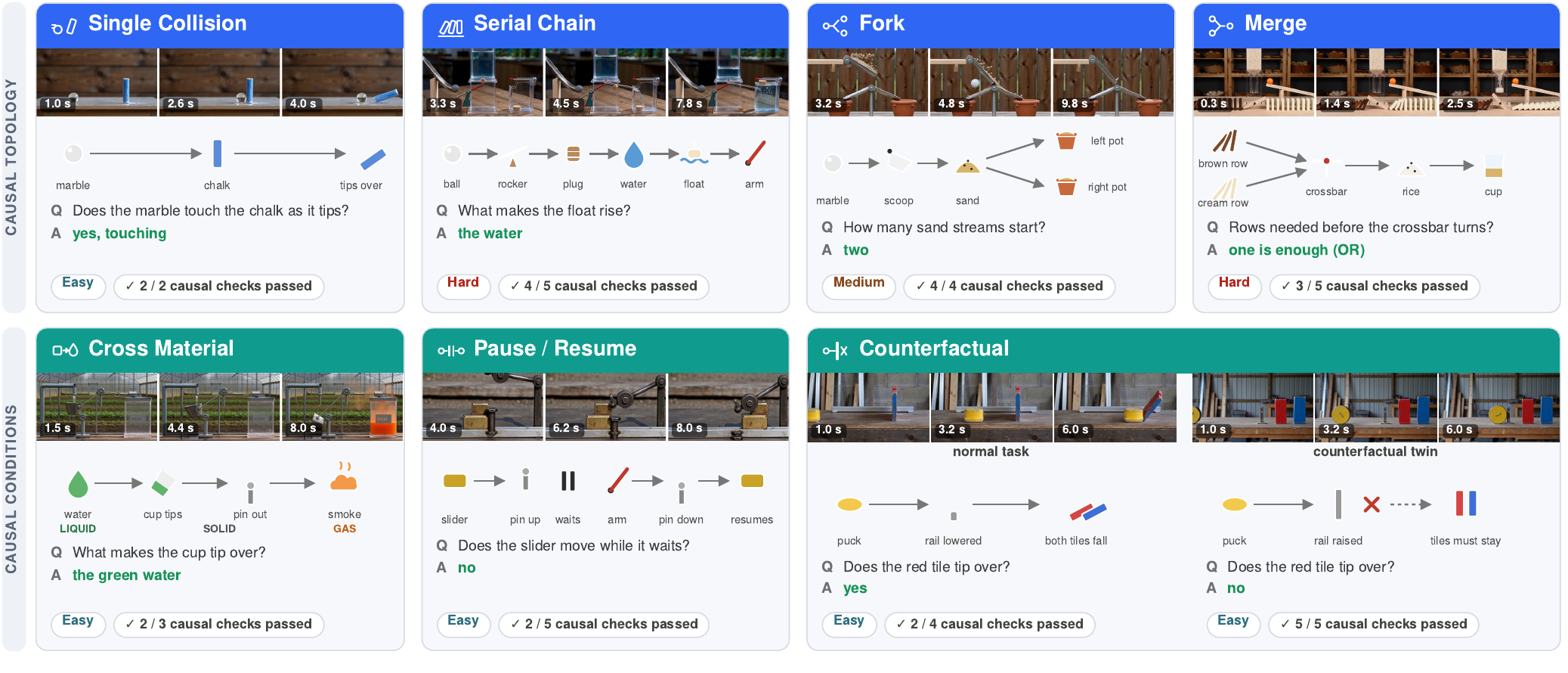}
\caption{\textbf{\benchmarkname{} spans four causal topologies and three causal conditions.} The upper row shows the four topologies and the lower row the three conditions. Each panel shows three timestamped keyframes per clip, the causal chain, a question and answer, difficulty, and verified causal units (the Merge question illustrates the trigger rule). The counterfactual panel pairs a normal task with its twin, changing one condition to stop the chain.}
\label{fig:dcb_concept}
\end{figure}

\benchmarkname{} measures whether each causal link of an event chain holds in a generated video (Figure~\ref{fig:dcb_concept}), reporting the causal chain score apart from realism.
Event order alone cannot show that the loss of support caused the fall.
No benchmark task appears in planner training (Appendix~\ref{app:data}). In a tampering test on code rendering clips, reversal lowers a positive CCS in eight of ten cases and shuffling the four quarters in nine, confirming that the measures track causality rather than appearance (Appendix~\ref{app:dcb}).

\subsection{Task Representation}
Each task is a causal graph whose nodes are events with a subject, physical type, material, and trigger, and whose edges record how one event causes the next through contact, a threshold crossing, loss of support, or a medium such as liquid.
The graphs cover four causal topologies, single collision, serial chain, fork, and merge, and three causal conditions, cross material, pause/resume, and counterfactual (Figure~\ref{fig:dcb_concept}).
\benchmarkname{} contains 84 tasks (34 easy, 30 medium, and 20 hard) in 42 normal and counterfactual pairs, where each twin changes one condition to stop the chain at a specified point and avoid forbidden events.
GPT-5.6 drafts tasks from seven seeds written by hand, a deterministic checker rejects cycles, uncaused events, and twins changing multiple conditions, and an insertion pass adds 94 skipped intermediate events.
\subsection{VLM as a Causal Judge}
\label{sec:causal_judge}
Asked whether A caused B, judges answer yes almost regardless of the video. We ask judges to report visible measurements and let a program decide.
Questions generated from the task graph ask when each event starts, what caused a motion, whether two objects touch, and whether a forbidden event occurs. GPT-5.6 and Qwen3.8-27B inspect 8 fps frames with timestamps without seeing the generation prompt, answering each question in two phrasings with three samples per phrasing, and a verdict counts only when both judges agree.
Each task decomposes into causal units judged verified, broken, or unscoreable, with full unit rules in Appendix~\ref{app:dcb}. A unit is broken when both judges agree that any condition fails, and unscoreable when no condition has an agreed failure while at least one condition lacks an agreed answer.
A causal edge from A to B is verified when B moves clearly, starts after A with a 0.25 second tolerance, is attributed to the correct cause, has a delay from A reaching B to B starting within the window of its edge type where one applies (up to 0.6 seconds for contact and 1.5 seconds for loss of support or a medium), and touches A when it starts.
A merge unit checks its trigger rule, such as all inputs or $k$ of $n$, against the arrival times of its inputs, and a pause unit requires stillness of at least 0.5 seconds and a resumption no earlier than its condition.
A twin adds a reach unit, which requires the object to arrive, and forbidden units, which require each forbidden event to stay absent, and each passes only when its upstream or gating unit is verified, preventing an empty or frozen video from passing either.
For a set of videos $\mathcal{I}$ with causal units $\mathcal{U}_i$, the causal chain score (CCS) averages the share of verified units within each video and then across all videos:
\begin{equation}
    \mathrm{CCS}=\frac{1}{|\mathcal{I}|}\sum_{i\in\mathcal{I}}\frac{1}{|\mathcal{U}_i|}\sum_{\nu\in\mathcal{U}_i}\mathbf{1}\left[\nu\ \text{verified}\right],
    \label{eq:pixelchain_score}
\end{equation}
where unscoreable units stay in the denominator.
Chain depth (Depth) is the consecutive verified prefix starting from the first event, expressed as a percentage of the chain length, and strict success (Strict) counts, out of 84, the videos with every unit verified and a correct final state. Realism (Real.) averages the 1 to 5 ratings that GPT-5.6 and Qwen3.8-27B give to still frames at 20\%, 50\%, and 80\% of each video, and a frame counts as plastic when both GPT-5.6 and Qwen3.8-27B flag a plastic look.

\section{Experiments}
\label{sec:experiment}
The experiments answer three research questions.
\textbf{(RQ1) Path Learning:} do \textit{measured outcomes} teach the planner \textit{better computation paths}?
\textbf{(RQ2) Computation Decision:} \textit{which processes} should be computed, with which \textit{tools} and \textit{event constraints}?
\textbf{(RQ3) Visual Delivery:} which \textit{representation} carries computed timing, motion, and structure into the video \textit{without losing realism}?
The planner and \rlname{} studies of Section~\ref{sec:exp_ablation} answer RQ1, the tool and harness ablations answer RQ2, and Sections~\ref{sec:exp_main}, \ref{sec:exp_quant}, and~\ref{sec:exp_qual} answer RQ3.

\subsection{Experimental Setup}
\paragraph{Datasets and Benchmarks.}
The planner is trained on \datasetname{}, drawn from the VideoPhy-2~\cite{videophy2} train split and synthesized requests. We remove requests with a Jaccard similarity of at least 0.50 to any benchmark prompt using words longer than three letters, and filter synthetic chain requests against \benchmarkname{} at 0.35 after removing shared camera and twin sentences.
The dataset holds 91,994 supervised records (84,891 single turn decisions, 6,560 multitool decisions, and 543 executed multitool trajectories) and 11,005 RL prompts with verifiable physical quantities (Appendix~\ref{app:data}).
Path effects are measured on LTX-2.5 with about 40 requests per family and two seeds (Appendix~\ref{app:pairsft}).
PhyGenBench~\cite{phygenbench} has 160 mechanics, optics, thermal, and material prompts, VBench-2.0 Physics~\cite{vbench2} tests mechanics, thermal, and material laws, VideoPhy-2~\cite{videophy2} has 590 test requests with 180 in its hard subset, and \benchmarkname{} has 84 tasks in 42 pairs (Section~\ref{sec:pixelchainbench}).
Local rows pair each base generator with its \methodname{} version under the same requests, seeds, clip lengths, and evaluators, thereby isolating the plan's gain.

\paragraph{Evaluation Metrics.}
PhyGenBench reports physical consistency per domain with an average that weights each prompt equally, and VBench-2.0 Physics scores adherence to each prompt's physical law.
VideoPhy-2 reports percentage pass rates for semantic adherence (SA) and physical commonsense (PC) at a score of at least 4, where Joint requires both on the same video.
On \benchmarkname{} we use the Section~\ref{sec:pixelchainbench} measures, and ablations add the CCS of the computed reference (Ref.) rendered before generation.

\paragraph{Implementation Details.}
Qwen3-VL-8B-Instruct~\cite{qwen3vl} initializes the planner, which \sftname{} and \rlname{} train with LoRA~\cite{hu2022lora} of rank 64 and $\alpha=128$, GPT-5.6 is the fixed coder, and the released checkpoints of LTX-2.5~\cite{hacohen2025ltx2} and Wan2.1-VACE~\cite{vace} at 1.3B and 14B stay frozen under the settings in Appendix~\ref{app:exp_details}. Ablations use LTX-2.5.
Each \rlname{} step draws eight plans, including one greedy plan, for each of 64 requests with $\beta=0.1$.
LTX-2.5 renders 1280$\times$704 at 24 fps for the length of each task, 10.0 seconds on 74 tasks of \benchmarkname{} and 5.0 seconds on the other 10, and Wan2.1-VACE renders its native 81 frames at 16 fps.
References are resampled to the clip length with caption times rescaled, and the edge reference enters LTX-2.5 through its Layout-To-Render IC-LoRA and Wan2.1-VACE through its Canny control input. Appendix~\ref{app:exp_details} lists model sources, checkpoints, evaluation protocols, and baseline settings.

\paragraph{Baselines.}
Our baselines pass the prompt directly to the generator, with a first frame drawn by Qwen-Image, or after a GPT-5.6 rewrite. Code rendering runs a Blender program written by GPT-5.6, and the checked render revises it twice after a vision language model inspects sampled frames for causal and contact errors.
On \benchmarkname{}, NEWTON, Code Video Model, PhyT2V, and PhyEvolve use GPT-5.6 as their language model and run on LTX-2.5, isolating the plan and handoff.
PhyGDPO runs on Wan2.1-T2V-14B with its released LoRA, CausalMotion runs on LTX-Video (Table~\ref{tab:supp_dcb_baseline_settings} lists their code and generator settings).

\subsection{Main Results}
\label{sec:exp_main}
\begin{table*}[!t]
\centering
\newcommand{\pub}[1]{\textcolor{gray}{#1}}
\newcommand{\prowii}[3]{\pub{#1} & \pub{#2} & \pub{#3}}
\renewcommand{\gain}[1]{{\color{gaingreen}\fontsize{5.8}{6}\selectfont+#1}}
\fontsize{8pt}{9.6pt}\selectfont
\setlength{\tabcolsep}{2pt}
\renewcommand{\arraystretch}{1.05}
\begin{minipage}[t]{0.51\textwidth}\centering\vspace{0pt}
\begin{tabular*}{\linewidth}{@{\extracolsep{\fill}}lccccc@{}}
\toprule
\multicolumn{6}{c}{\textbf{PhyGenBench}~\cite{phygenbench}} \\
\cmidrule(lr){1-6}
\textbf{Methods} & \textbf{Mech.}$\uparrow$ & \textbf{Opt.}$\uparrow$ & \textbf{Ther.}$\uparrow$ & \textbf{Mat.}$\uparrow$ & \textbf{Avg.}$\uparrow$ \\
\midrule
\multicolumn{6}{@{}l}{\emph{General Video Generation Model}} \\
Wan2.1-T2V-14B~\cite{wan2025} & 0.43 & \second{0.68} & 0.46 & 0.42 & 0.51  \\
CogVideoX-5B~\cite{cogvideox} & 0.39 & 0.55 & 0.40 & 0.42 & 0.45  \\
Gen-3~\cite{runway2024gen3} & 0.45 & 0.57 & 0.49 & 0.51 & 0.51  \\
LTX-Video-2B~\cite{ltxvideo} & 0.51 & 0.58 & 0.48 & 0.45 & 0.51  \\
\midrule
\multicolumn{6}{@{}l}{\emph{Physics Aware Video Generation Model}} \\
PhyT2V~\cite{phyt2v} & 0.45 & 0.55 & 0.43 & 0.53 & 0.50  \\
VideoDPO~\cite{videodpo} & 0.48 & 0.60 & 0.47 & \second{0.58} & 0.54  \\
DiffPhy~\cite{diffphy} & 0.53 & 0.59 & \second{0.58} & 0.46 & 0.54  \\
PhyGDPO~\cite{phygdpo} & \second{0.55} & 0.60 & \second{0.58} & 0.47 & 0.55  \\
\midrule
\multicolumn{6}{@{}l}{\emph{Agentic Video Generation}} \\
NEWTON~\cite{newton} & 0.50 & 0.65 & 0.52 & 0.54 & 0.56  \\
VideoCoCo~\cite{videococo} & \best{0.56} & 0.61 & 0.51 & 0.53 & 0.56  \\
LTX-2.5~\cite{hacohen2025ltx2} & 0.41 & 0.53 & 0.40 & 0.39 & 0.44  \\
\rowcolor{dcpanel}\quad + \textbf{\methodname{}} & \second{0.55} & \best{0.69} & \best{0.64} & \best{0.59} & \best{0.62}\gain{.18}  \\
Wan2.1-VACE-1.3B~\cite{vace} & 0.49 & 0.61 & 0.44 & 0.37 & 0.49  \\
\rowcolor{dcpanel}\quad + \textbf{\methodname{}} & 0.46 & 0.64 & 0.52 & 0.50 & 0.54\gain{.05}  \\
Wan2.1-VACE-14B~\cite{vace} & 0.46 & 0.65 & 0.38 & 0.38 & 0.48  \\
\rowcolor{dcpanel}\quad + \textbf{\methodname{}} & 0.51 & \best{0.69} & 0.54 & 0.53 & \second{0.58}\gain{.10}  \\
\bottomrule
\end{tabular*}
\end{minipage}\hfill
\begin{minipage}[t]{0.47\textwidth}\centering\vspace{0pt}
\begin{tabular*}{\linewidth}{@{\extracolsep{\fill}}lcccc@{}}
\toprule
\multicolumn{5}{c}{\textbf{\benchmarkname{}}} \\
\cmidrule(lr){1-5}
\textbf{Methods} & \textbf{CCS}$\uparrow$ & \textbf{Depth}$\uparrow$ & \textbf{Strict}$\uparrow$ & \textbf{Real.}$\uparrow$ \\
\midrule
\multicolumn{5}{@{}l}{\emph{General Video Generation Model}} \\
Wan2.1-T2V-14B~\cite{wan2025} & 0.06 & 17.6 & 1/84 & 3.55  \\
CogVideoX-5B~\cite{cogvideox} & 0.01 & 9.2 & 0/84 & 3.86  \\
HunyuanVideo~\cite{hunyuan} & 0.00 & 6.5 & 0/84 & 4.09  \\
LTX-Video-2B~\cite{ltxvideo} & 0.00 & 2.0 & 0/84 & 2.85  \\
\midrule
\multicolumn{5}{@{}l}{\emph{Physics Aware Video Generation Model}} \\
PhyT2V~\cite{phyt2v} & 0.11 & 25.2 & 3/84 & \second{4.31}  \\
PhyGDPO~\cite{phygdpo} & 0.09 & 23.8 & 1/84 & 4.02  \\
CausalMotion~\cite{causalmotion} & 0.11 & 23.9 & 0/84 & 3.46  \\
\midrule
\multicolumn{5}{@{}l}{\emph{Agentic Video Generation}} \\
Code Video Model~\cite{codevideomodel} & 0.26 & \second{46.3} & 3/84 & 3.03  \\
NEWTON~\cite{newton} & 0.12 & 24.7 & 3/84 & 3.60  \\
PhyEvolve~\cite{phyevolve} & 0.15 & 33.1 & 2/84 & \best{4.58}  \\
LTX-2.5~\cite{hacohen2025ltx2} & 0.09 & 22.7 & 1.5/84 & 4.22  \\
\rowcolor{dcpanel}\quad + \textbf{\methodname{}} & \best{0.33}\gain{.24} & \best{46.8}\gain{24.1} & \second{8.5/84} & 4.13  \\
Wan2.1-VACE-1.3B~\cite{vace} & 0.02 & 12.0 & 0/84 & 3.30  \\
\rowcolor{dcpanel}\quad + \textbf{\methodname{}} & 0.30\gain{.28} & 45.2\gain{33.2} & \best{10/84} & 4.05  \\
Wan2.1-VACE-14B~\cite{vace} & 0.06 & 19.8 & 1/84 & 3.29  \\
\rowcolor{dcpanel}\quad + \textbf{\methodname{}} & \second{0.31}\gain{.25} & 45.3\gain{25.5} & 8/84 & 3.92  \\
\bottomrule
\end{tabular*}
\end{minipage}
\par\vspace{7pt}
\begin{minipage}[t]{0.51\textwidth}\centering\vspace{0pt}
\begin{tabular*}{\linewidth}{@{\extracolsep{\fill}}lcccc@{}}
\toprule
\multicolumn{5}{c}{\textbf{VBench-2.0 Physics}~\cite{vbench2}} \\
\cmidrule(lr){1-5}
\textbf{Methods} & \textbf{Mech.}$\uparrow$ & \textbf{Ther.}$\uparrow$ & \textbf{Mat.}$\uparrow$ & \textbf{Avg.}$\uparrow$ \\
\midrule
HunyuanVideo~\cite{hunyuan} & \second{0.76} & 0.57 & 0.64 & 0.66  \\
CogVideoX-1.5~\cite{cogvideox} & \best{0.81} & \second{0.67} & \best{0.83} & \best{0.77}  \\
Wan2.1-T2V-14B~\cite{wan2025} & 0.54 & 0.51 & 0.35 & 0.47  \\
\midrule
LTX-2.5~\cite{hacohen2025ltx2} & 0.58 & 0.47 & 0.50 & 0.52  \\
\rowcolor{dcpanel}\quad + \textbf{\methodname{}} & \second{0.76} & \best{0.72} & \second{0.76} & \second{0.75}\gain{.23}  \\
Wan2.1-VACE-1.3B~\cite{vace} & 0.52 & 0.51 & 0.33 & 0.45  \\
\rowcolor{dcpanel}\quad + \textbf{\methodname{}} & 0.59 & 0.64 & 0.66 & 0.63\gain{.18}  \\
Wan2.1-VACE-14B~\cite{vace} & 0.55 & 0.46 & 0.37 & 0.46  \\
\rowcolor{dcpanel}\quad + \textbf{\methodname{}} & 0.75 & 0.64 & 0.62 & 0.67\gain{.21}  \\
\bottomrule
\end{tabular*}
\end{minipage}\hfill
\begin{minipage}[t]{0.47\textwidth}\centering\vspace{0pt}
\begin{tabular*}{\linewidth}{@{\extracolsep{\fill}}lcc@{}}
\toprule
\multicolumn{3}{c}{\textbf{VideoPhy-2}~\cite{videophy2}} \\
\cmidrule(lr){1-3}
\textbf{Methods} & \textbf{Joint (\%)}$\uparrow$ & \textbf{Hard (\%)}$\uparrow$ \\
\midrule
Wan2.1-T2V-14B~\cite{wan2025} & 24.41 & 6.11  \\
CogVideoX-5B~\cite{cogvideox} & 25.93 & 5.00  \\
\prowii{NEWTON~\cite{newton}}{29.66}{12.22}  \\
\midrule
LTX-2.5~\cite{hacohen2025ltx2} & 25.76 & 4.44  \\
\rowcolor{dcpanel}\quad + \textbf{\methodname{}} & \best{29.49} & \best{8.89}\gain{4.45}  \\
Wan2.1-VACE-1.3B~\cite{vace} & 22.71 & 5.00  \\
\rowcolor{dcpanel}\quad + \textbf{\methodname{}} & 26.27 & 6.11\gain{1.11}  \\
Wan2.1-VACE-14B~\cite{vace} & 23.90 & 3.89  \\
\rowcolor{dcpanel}\quad + \textbf{\methodname{}} & \second{27.63} & \second{7.22}\gain{3.33}  \\
\bottomrule
\end{tabular*}
\end{minipage}
\caption{\textbf{Comparisons on PhyGenBench, VBench-2.0 Physics, VideoPhy-2, and \benchmarkname{}.} Shaded rows pair three frozen generators with \methodname{} on identical requests, and green numbers give gains over each base model, in percentage points for VideoPhy-2. All \benchmarkname{} rows are local runs. Hard is the VideoPhy-2 Joint pass rate on its 180 hard requests. Appendix~\ref{app:exp_details} gives protocols and baseline settings, and Appendix~\ref{app:dcb_analysis} gives more \benchmarkname{} results. Bold and underline mark the top two results, excluding the gray NEWTON row, which runs on LTX-Video-2B, verifies with the VideoPhy-2 judge, and replans up to five times.}
\label{tab:main_results}
\end{table*}

\paragraph{Single Stage Physical Phenomena.}
PhyGenBench and VideoPhy-2 span many phenomena unfolding in one stage, testing whether the planner picks the right computation per request.
On PhyGenBench, \methodname{} raises the average score of all three backbones over direct generation (Table~\ref{tab:main_results}), from 0.44 to 0.62 on LTX-2.5, from 0.49 to 0.54 on Wan2.1-VACE-1.3B, and from 0.48 to 0.58 on Wan2.1-VACE-14B.
The gains concentrate on thermal and material phenomena, which the thermal and color solvers compute directly.
On VideoPhy-2, the joint pass rate rises from 25.76\% to 29.49\%, from 22.71\% to 26.27\%, and from 23.90\% to 27.63\%, and the hard subset pass rate rises on all three generators, doubling from 4.44\% to 8.89\% on LTX-2.5.
VBench-2.0 Physics rises from 0.52 to 0.75, 0.45 to 0.63, and 0.46 to 0.67.

\begin{figure}[t]
\centering
\includegraphics[width=\textwidth]{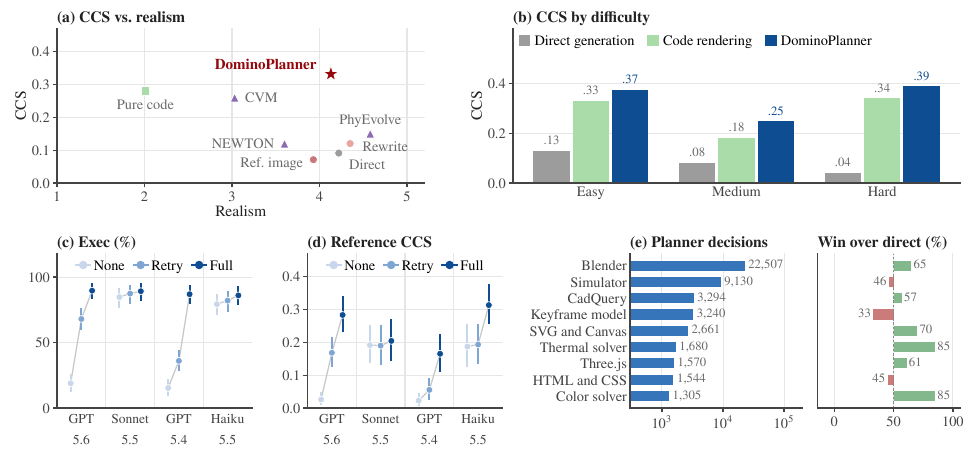}
\caption{\textbf{Code supplies causality, generation supplies realism, and \harnessname{} keeps coders usable.} (a) \benchmarkname{} methods by realism and CCS (Pure code is code rendering). (b) CCS by difficulty (34 easy, 30 medium, 20 hard). (c) Exec and (d) reference CCS over 74 code decisions across three draws with 95\% intervals (Table~\ref{tab:supp_harness_coder}), with fixed plans across GPT-5.6, Claude Sonnet 5.5, GPT-5.4, and Claude Haiku 5.5. Retry rewrites failed code without checks at the same budget, and Full runs all \harnessname{} checks. (e) \datasetname{} decisions per tool family (log scale, Simulator merges Genesis and MuJoCo contact) and paired win rate over direct generation (fallbacks direct, ties half, physics paragraph off).}
\label{fig:dcb_analysis}
\end{figure}

\paragraph{Multistage Causal Chains.}
\benchmarkname{} chains phenomena into ordered stages, testing whether computed event structure survives.
Code supplies causality without realism (Figure~\ref{fig:dcb_analysis}(a), Table~\ref{tab:pixelchain_results}): code rendering reaches 0.28 CCS at 2.01 realism.
\methodname{} combines both (Table~\ref{tab:main_results}), more than tripling LTX-2.5 CCS from 0.09 to 0.33 over two seeds at 4.13 realism while lifting Wan2.1-VACE-1.3B (0.02 to 0.30) and Wan2.1-VACE-14B (0.06 to 0.31) with higher realism.
In Table~\ref{tab:main_results}, \methodname{} leads in CCS (0.33) and Depth (46.8\%), ahead of Code Video Model (0.26 CCS at 3.03 realism) and PhyEvolve (0.15 at 4.58).

\subsection{Quantitative Analysis}
\label{sec:exp_quant}
\paragraph{Difficulty and Counterfactual Twins.}
The advantage of \methodname{} peaks on hard tasks (Figure~\ref{fig:dcb_analysis}(b)), with leads over direct generation of 0.24 on easy, 0.17 on medium, and 0.35 on hard tasks, whose forks, merges, and pauses a reference video makes explicit.
On the 42 counterfactual twins, where a changed condition stops the chain, \methodname{} scores 0.32 and direct LTX-2.5 scores 0.10 (Table~\ref{tab:supp_twins}). The paired gain is 0.22 (95\% interval 0.09 to 0.34), and 45\% of \methodname{} still frames look plastic against 92\% for code rendering.

\paragraph{Survival of Computed Structure.}
Across 55 tasks, 62\% and 50\% of the 119 causal units verified by both judges in the checked render stay verified in \methodname{} videos over two seeds (95\% intervals 52\% to 72\% and 37\% to 61\%). At most 3\% turn broken, while the generator lifts realism from 2.02 for the checked render to 4.13.
Without the reference, these units hold in 7\% to 12\% of direct generations and 11\% to 16\% with the planner caption alone, showing that the reference carries the computed structure.
On Wan2.1-VACE-1.3B, a GPT-5.6 rewrite seeing the task event graph scores 0.023, near the 0.02 of direct generation, against 0.30 for \methodname{} (Table~\ref{tab:supp_textonly}), confirming the same transfer on this generator.

\paragraph{Length of the Reference.}
In the reference length study with the plan and generator fixed, CCS rises monotonically from 0.18 at 0.5 seconds to 0.30 at 5.0 seconds and reaches 0.33 with the full reference, while realism changes by less than 0.1.
Presentation decides how much of a plan survives.

\paragraph{Inference Cost.}
On one A100 with LTX-2.5 at 121 frames, estimates from measured stage medians (Appendix~\ref{app:lazyrl}) place a caption only route at 1.13 times and a tool route at 1.99 times the 238.3 seconds of direct generation.
\methodname{} generates each video once, whereas NEWTON generates at least twice per prompt and requires an estimated 1.12 to 5.36 times the wall time of \methodname{}.

\subsection{Qualitative Analysis}
\label{sec:exp_qual}
\begin{figure}[t]
\centering
\includegraphics[width=\textwidth]{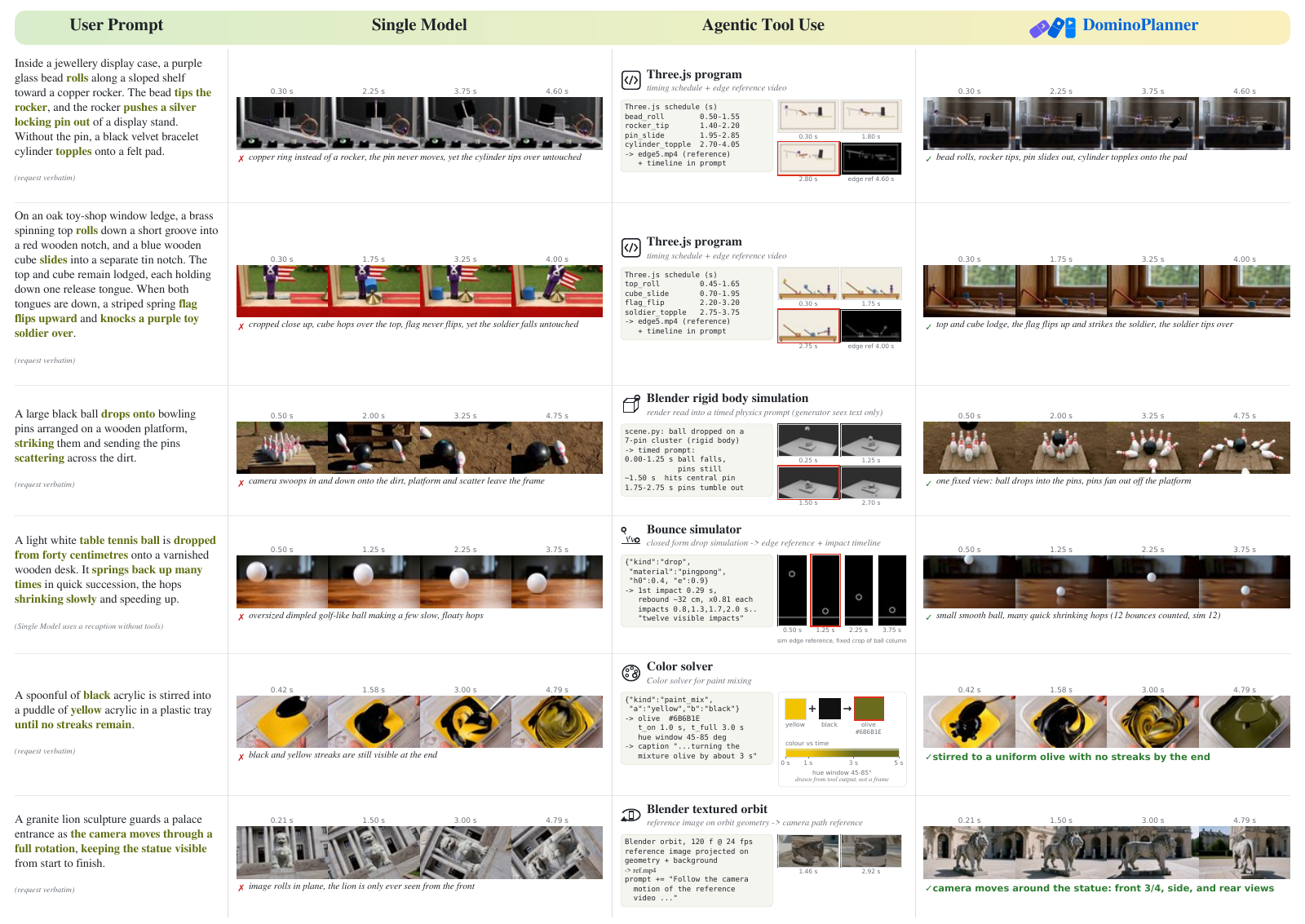}
\caption{\textbf{Computed controls correct the physical failures of a single video model.} Each row shows the user prompt, LTX-2.5 without tools (Single Model), the tool outputs \harnessname{} uses to prepare controls (Agentic Tool Use), and \methodname{}. Single Model uses the verbatim request except in the table tennis row (recaption without tools). Red boxes mark key draft frames, pairs share a seed, and Appendix~\ref{app:qual} gives more \benchmarkname{} examples.}
\label{fig:qualitative}
\end{figure}

In the bead, rocker, and pin chain of Figure~\ref{fig:qualitative}, each part may move only after the previous one strikes it, and direct generation never moves the pin.
The Three.js program tips the rocker from 1.40 to 2.20 seconds and starts the pin slide at 1.95 seconds. The edge reference shows each contact before its response, and the video preserves this order until the cylinder topples, turning program dependencies into enabling states, contacts, and responses. In the second chain, the top and cube lodge before the spring flag flips and strikes the toy soldier, whereas direct generation topples the soldier while the flag never moves.

Computed quantities also fix single events missed by a single video model.
The closed-form drop simulation predicts twelve visible table tennis impacts with shrinking rebounds. \methodname{} shows twelve quick hops, whereas LTX-2.5 with a recaption without tools makes a few slow hops of an oversized ball.
The color solver computes uniform olive for the stirred acrylic that direct generation leaves streaked black and yellow. The timed physics prompt from the Blender rigid body scene keeps the ball and pins in one fixed view, and the Blender orbit carries the camera through side and rear views of the granite lion, which direct generation shows only from the front. Appendix~\ref{app:qual} shows more twins, generator transfer, and serial chains.

\subsection{Ablation of \methodname{}}
\label{sec:exp_ablation}
\begin{table}[t]
\centering
\footnotesize
\setlength{\tabcolsep}{1.6pt}
\renewcommand{\arraystretch}{1.18}
\begin{minipage}[b]{0.36\textwidth}\centering
\setlength{\tabcolsep}{0.8pt}
\begin{tabular*}{\linewidth}{@{\extracolsep{\fill}}lccccc@{}}
\toprule
\textbf{Planner} & \textbf{\shortstack{Train-\\ed}} & \textbf{\shortstack{Outc.\\labels}} & \textbf{Ref.$\uparrow$} & \textbf{CCS$\uparrow$} & \textbf{Real.$\uparrow$} \\
\midrule
Claude Haiku 5.5 & \xmark & \xmark & 0.23 & 0.21 & 4.03 \\
GPT-5.6 & \xmark & \xmark & 0.24 & 0.20 & 4.02 \\
Qwen3-VL & \xmark & \xmark & 0.09 & 0.16 & 3.92 \\
Qwen3-VL & \cmark & \xmark & 0.15 & 0.20 & 4.10 \\
\rowcolor{dcpanel}Qwen3-VL & \cmark & \cmark & \textbf{0.28} & \textbf{0.33} & \textbf{4.13} \\
\bottomrule
\end{tabular*}
\end{minipage}\hfill
\begin{minipage}[b]{0.33\textwidth}\centering
\begin{tabular*}{\linewidth}{@{\extracolsep{\fill}}lcccccc@{}}
\toprule
\textbf{RL} & \textbf{\shortstack{Eager\\rew.}} & \textbf{\shortstack{Lazy\\share}} & \textbf{\shortstack{GPU\\h/step$\downarrow$}} & \textbf{Ref.$\uparrow$} & \textbf{CCS$\uparrow$} & \textbf{Real.$\uparrow$} \\
\midrule
\xmark & \xmark & 0 & 0 & 0.20 & 0.22 & 4.13 \\
\cmark & \cmark & 0 & 1.5 & 0.20 & 0.24 & 4.12 \\
\cmark & \xmark & 1/4 & 32 & 0.16 & 0.27 & \textbf{4.15} \\
\cmark & \cmark & 1 & 112 & 0.25 & \textbf{0.36} & 4.11 \\
\rowcolor{dcpanel}\cmark & \cmark & 1/4 & 33 & \textbf{0.28} & 0.33 & 4.13 \\
\bottomrule
\end{tabular*}
\end{minipage}\hfill
\begin{minipage}[b]{0.287\textwidth}\centering
\begin{tabular*}{\linewidth}{@{\extracolsep{\fill}}cccccc@{}}
\toprule
\textbf{\shortstack{Phys.\\solv.}} & \textbf{\shortstack{Scene\\prog.}} & \textbf{\shortstack{Key-\\frame}} & \textbf{Ref.$\uparrow$} & \textbf{CCS$\uparrow$} & \textbf{Real.$\uparrow$} \\
\midrule
\xmark & \xmark & \xmark & 0.00 & 0.11 & 4.13 \\
\xmark & \cmark & \cmark & 0.18 & 0.14 & \textbf{4.16} \\
\cmark & \xmark & \cmark & 0.00 & 0.15 & 4.15 \\
\cmark & \cmark & \xmark & 0.10 & 0.16 & 4.14 \\
\rowcolor{dcpanel}\cmark & \cmark & \cmark & \textbf{0.28} & \textbf{0.33} & 4.13 \\
\bottomrule
\end{tabular*}
\end{minipage}
\par\smallskip
\normalsize
\begin{minipage}[t]{0.36\textwidth}
\captionof{table}{\textbf{Planner design.} All three Qwen3-VL rows use Qwen3-VL-8B-Instruct, trained variants share the SFT and RL setup, and Outc.\ marks paired outcome labels.}
\label{tab:abl_planner}
\end{minipage}\hfill
\begin{minipage}[t]{0.33\textwidth}
\captionof{table}{\textbf{\rlname{} design.} Each step draws eight plans per request, including one greedy plan, and submits the lazy share for video generation (Appendix~\ref{app:lazyrl}).}
\label{tab:abl_rl}
\end{minipage}\hfill
\begin{minipage}[t]{0.27\textwidth}
\captionof{table}{\textbf{Effect of code tool groups.} Row 1 uses no tools, the next three each omit one group, and the last uses all groups.}
\label{tab:abl_tools}
\end{minipage}
\end{table}

\paragraph{Effect of the Planner.}
Table~\ref{tab:abl_planner} varies the planner with the GPT-5.6 coder fixed on \benchmarkname{}.
Paired outcome training lifts performance (Appendix~\ref{app:pairsft}): \methodname{} reaches 0.33 CCS, above phrasing labels (0.20), GPT-5.6 (0.20), Claude Haiku 5.5 (0.21), and the base model (0.16).
Ref.\ and CCS separate decision from video: GPT-5.6 yields Ref.\ 0.24 and CCS 0.20 against 0.28 and 0.33 for \methodname{}.

\paragraph{Effect of \rlname{}.}
Table~\ref{tab:abl_rl} trains \rlname{} from \sftname{} with eight plans per request, including one greedy plan (Appendix~\ref{app:lazyrl}). Eager verification takes 0.5 seconds against about 475 seconds summed across the five rollout stage medians before judging, and eight plans take 4.0 seconds against about 63 minutes for eight such rollouts. \rlname{} submits the greedy plan and one sampled plan per request for video generation. \rlname{} raises CCS from 0.22 to 0.33 at 33 GPU hours per step, whereas rendering all eight reaches 0.36 at 112 GPU hours per step (3.4 times the cost). Both reward sources contribute: dropping the eager reward lowers CCS to 0.27, and dropping the lazy reward lowers it to 0.24, near the 0.22 of \sftname{}.

\paragraph{Effect of Code Tool Groups.}
Planner decisions follow a long tail from 22,507 for Blender to 1,305 for the Color solver (Figure~\ref{fig:dcb_analysis}(e)). Table~\ref{tab:abl_tools} drops one tool group: physics solvers, scene programs, or the keyframe model.
Removing all tools drops CCS the most (0.33 to 0.11), physics solvers cause the largest single group drop (to 0.14), and dropping any group lowers CCS to 0.14 to 0.16.
Paired win rates over direct generation are 85\% for color and thermal solvers and 65\% for Blender, showing two long tail tools win most often.

\paragraph{Effect of \harnessname{}.}
Figures~\ref{fig:dcb_analysis}(c,d) keep the planner decisions on \benchmarkname{} fixed and vary the coder.
Over three draws, unchecked execution spans 15\% to 85\% as GPT coders drift from interfaces, retries reach 36\% to 87\%, and \harnessname{} holds all coders at 86\% to 90\% (Table~\ref{tab:supp_harness_coder}). Verification, not more attempts, closes the gap between coders.
With every check, the reference CCS of GPT-5.6 and GPT-5.4 rises significantly from 0.03 or less to 0.28 and 0.16, while the Claude coders, which already execute most plans unchecked, move from 0.19 to 0.20 (Claude Sonnet 5.5) and 0.31 (Claude Haiku 5.5).

\section{Conclusion}
\label{sec:conclusion}

We present \methodname{}, which learns to compose code tools into executable physical plans that compute interactions and coordinate dependent events before video synthesis.
Tool routes are executed and verified before their numerical, structural, and appearance controls condition frozen video generators, delivering consistent gains across general physical benchmarks and multistage causal chains.
Physical reasoning becomes a policy over executable controls, moving causal dynamics from pixel prediction to verifiable code execution.\label{maintext:end}

\clearpage
\newpage
\bibliographystyle{assets/plainnat}
\bibliography{paper}

\clearpage
\newpage
\beginappendix
\makeatletter\setlength{\@fptop}{0pt}\setlength{\@fpsep}{12pt}\setlength{\@fpbot}{0pt plus 1fil}\makeatother
\section{Method and \harnessname{} Details}
\label{app:method}

\methodname{} plans over eleven code tools grouped into physics simulators and solvers, scene programs, and a keyframe model, alongside a GPT-5.6 vision language critic that inspects rendered evidence (Section~\ref{section:model}). Every tool sits behind one shared interface linking a program, its execution context, and a returned observation: the planner names each tool $r_h$ of the route $\mathbf{r}=(r_1,\ldots,r_H)$ with its subtask $s_h$, the fixed GPT-5.6 coder writes the program, and execution returns the evidence $z=\mathcal{E}_{\mathbf{r}}(c)$ that \harnessname{} verifies against $\sigma$. Table~\ref{tab:A1_backends} lists the pinned backend, version, and compute stage of every tool. The browser tools share one headless Chromium path, and Blender renders the CadQuery geometry and orbit views.

\begin{table}[!htbp]
\centering
\caption{\textbf{Every code tool runs on a pinned backend, with program authoring on CPU and rendering or simulation on the listed stage.} Versions are the installed packages in our \harnessname{} environment across training and inference.}
\label{tab:A1_backends}
\footnotesize
\setlength{\tabcolsep}{3pt}
\renewcommand{\arraystretch}{1.08}
\begin{tabularx}{\linewidth}{@{}l>{\raggedright\arraybackslash}X>{\raggedright\arraybackslash}p{0.25\linewidth}l@{}}
\toprule
\textbf{Tool} & \textbf{Backend} & \textbf{Version} & \textbf{Runs on} \\
\midrule
Blender & bpy under Python 3.11 & bpy 5.0.1 & GPU \\
Orbit renderer & bpy along a camera orbit & bpy 5.0.1 & GPU \\
CadQuery & CadQuery with OCP, rendered by Blender & CadQuery 2.8.0, OCP 7.9.3 & CPU, render on GPU \\
Genesis & Genesis under Python 3.12 & genesis-world 1.4.4 & GPU \\
MuJoCo contact & MuJoCo rigid contact simulation & MuJoCo 3.17.0 & GPU \\
Thermal solver & numerical solver in NumPy and SciPy & NumPy 2.3.5, SciPy 1.17.1 & CPU \\
Color solver & numerical solver in NumPy and SciPy & NumPy 2.3.5, SciPy 1.17.1 & CPU \\
Three.js & headless Chromium through Playwright & Playwright 1.55.0, Three.js r149 & GPU \\
SVG and Canvas & headless Chromium through Playwright & Playwright 1.55.0 & GPU \\
HTML and CSS & headless Chromium through Playwright & Playwright 1.55.0 & GPU \\
Keyframe model & Qwen-Image at 1344$\times$768, edited by Qwen-Image-Edit-2511 & official open weights & GPU \\
\bottomrule
\end{tabularx}
\end{table}

\paragraph{Decision Preserving Execution and Ordered Checks.}
\harnessname{} executes each planner decision $d=(g,\mathbf{r},\sigma,\kappa)$ unaltered, verifies computed evidence before generation, and converts accepted outputs into generator controls across data construction, reinforcement learning, and inference (Section~\ref{sec:harness}, Algorithm~\ref{alg:harness}). The harness may repair, rewrite, or reject a program, while keeping the route $\mathbf{r}$, specification $\sigma$, and channels $\kappa$ unchanged, and when $\mathbf{r}$ is empty the generator receives the planner caption directly. Before verification begins, deterministic repairs absorb backend interface drift, such as eight ordered rewrites for Blender 5 that are kept only when the program still parses without undefined names. Four checks then run in order of cost across three levels (Table~\ref{tab:A2_checks}): a contract check and a deterministic code critic at the code level, a render level technical gate decoding 24 evenly spaced grayscale frames to reject blank, frozen, or truncated clips and missing objects, and physics verification scoring $\mathrm{chk}(z;\mathcal{Q})=\frac{1}{|\mathcal{Q}|}\sum_{q\in\mathcal{Q}}\mathbf{1}[q(z)]$ (Eq.~\eqref{eq:chk}) on event order, contact frames, timing, and rebound ratios. Each failed check returns an observation $o_k$ to the GPT-5.6 coder, and with $K=3$ a decision receives up to three programs. A revision $c_{k+1}$ is accepted only when it passes strictly more checks ($n(c_{k+1})>n(c_k)$), and the executability guard routes the decision to direct generation from the planner caption, $v\sim G_\omega(\cdot\mid x')$, if no program clears every check. The GPT-5.6 vision language critic also reviews rendered evidence as a feedback tool whose findings join the observation $o_k$ (Section~\ref{sec:harness}), and a solver value decides wherever the solver measures the quantity.

\begin{algorithm}[!htbp]
\caption{\harnessname{} executes one decision with ordered checks and bounded repair.}
\label{alg:harness}
\small
\begin{algorithmic}[1]
\Require request $x$, planner caption $x'$, decision $(g,\mathbf{r},\sigma,\kappa)$, attempt budget $K$
\If{$\mathbf{r}=\emptyset$} \Return $v\sim G_\omega(\cdot\mid x')$ \Comment{planner caption only}
\EndIf
\State $c_1\gets\mathrm{Coder}(s)$ for the subtasks $s$ assigned in $\mathbf{r}$
\For{$k=1,\ldots,K$}
  \State $c_k\gets\mathrm{Repair}(c_k)$,\quad $o_k\gets\mathrm{Contract}(c_k,\kappa)$, then $\mathrm{Critic}(c_k,s)$ if it passes \Comment{code level}
  \If{$o_k=\emptyset$}
    \State $z\gets\mathcal{E}_{\mathbf{r}}(c_k)$,\quad $o_k\gets\mathrm{Gate}(z)$ \Comment{render level}
    \If{$o_k=\emptyset$} \State $o_k\gets\mathrm{Verify}(z,\sigma)$ \Comment{physics level}
    \EndIf
    \If{$o_k=\emptyset$}
      \State $(x',u)\gets\mathcal{C}_\kappa(x,z)$ \Comment{verified values enter the caption}
      \State \Return $v\sim G_\omega(\cdot\mid x',u)$
    \EndIf
  \EndIf
  \If{$k>1$ \textbf{and} $n(c_k)\le n(c_{k-1})$}
    \State $c_k\gets c_{k-1}$,\quad $o_k\gets o_{k-1}$ \Comment{reject the revision, keep the incumbent}
  \EndIf
  \If{$k<K$}
    \State $c_{k+1}\gets\mathrm{Coder}(s,c_k,o_k)$ \Comment{repair from the observation}
  \EndIf
\EndFor
\State \Return $v\sim G_\omega(\cdot\mid x')$ \Comment{executability guard: planner caption only}
\end{algorithmic}
\end{algorithm}

\begin{table}[!htbp]
\centering
\caption{\textbf{\harnessname{} runs four checks in order of cost after deterministic repairs.} Each check runs only when earlier checks pass, and a failed check returns an observation $o_k$ naming the stage, defect, and listed failure type.}
\label{tab:A2_checks}
\footnotesize
\setlength{\tabcolsep}{3pt}
\renewcommand{\arraystretch}{1.08}
\begin{tabularx}{\linewidth}{@{}cll>{\raggedright\arraybackslash}X>{\raggedright\arraybackslash}p{0.2\linewidth}@{}}
\toprule
\textbf{Order} & \textbf{Level} & \textbf{Stage} & \textbf{What passes} & \textbf{Failure type} \\
\midrule
0 & Code & Deterministic repair & The program runs on the current backend without a change to what it expresses & Interface drift \\
1 & Code & Contract check & The program declares every output that its channels $\kappa$ require & Missing channel outputs \\
2 & Code & Code critic & The program expresses the motion, frame range, and outputs of its subtask $s$ & Subtask mismatch \\
 & Execution & $z=\mathcal{E}_{\mathbf{r}}(c)$ & Execution and rendering finish & Runtime error \\
3 & Render & Technical gate & The render is not blank, frozen, or truncated, and every required object stays in view & Blank or frozen render \\
4 & Physics & Verification against $\sigma$ & $\mathrm{chk}(z;\mathcal{Q})=1$ on the requirements of $\sigma$, such as event order, contact frames, and rebound ratios & Physics spec violated \\
\bottomrule
\end{tabularx}
\end{table}

\begin{figure}[!htbp]
\centering
\includegraphics[width=\textwidth]{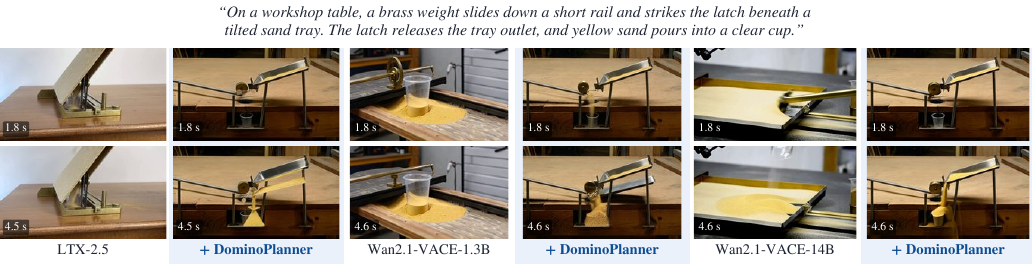}
\caption{\textbf{Applying one planner route to three frozen generators.} \methodname{} prepares controls for LTX-2.5, Wan2.1-VACE-1.3B, and Wan2.1-VACE-14B from the same plan, next to direct generation at 35\% and 90\% of the clip.}
\label{fig:case_generators}
\end{figure}

\section{Data and Training Details}
\label{app:training}

\subsection{\datasetname{}}
\label{app:data}
\datasetname{} supplies 91,994 supervised records for \sftname{} and 11,005 RL prompts with verifiable physical quantities $\mathcal{V}_x$ for \rlname{} (Table~\ref{tab:B2_composition}), drawing requests from the VideoPhy-2 train split and synthesized prompts filtered against every benchmark. Training requests with a Jaccard similarity of at least 0.50 to any benchmark prompt, computed over words longer than three letters, are removed. Synthetic chain requests meet a stricter 0.35 threshold against \benchmarkname{} after shared camera and twin sentences are removed, the highest remaining similarity is 0.26, and reading the closest pairs confirms that no benchmark task reappears.

\begin{table}[!htbp]
\centering
\caption{\textbf{\datasetname{} combines 91,994 supervised records with 11,005 RL prompts carrying verifiable physical quantities.} Supervised records train \sftname{}, while RL prompts carry the physical quantities $\mathcal{V}_x$ checked by \rlname{}.}
\label{tab:B2_composition}
\footnotesize
\begin{tabular}{llr}
\toprule
\textbf{Part} & \textbf{Record type} & \textbf{Records} \\
\midrule
Supervised & Single turn decisions & 84,891 \\
 & Multitool decisions & 6,560 \\
 & Executed multitool trajectories & 543 \\
 & \textbf{Total} & \textbf{91,994} \\
\midrule
RL & Prompts with verifiable physical quantities & 11,005 \\
\bottomrule
\end{tabular}
\end{table}

\subsection{\sftname{}}
\label{app:pairsft}
\sftname{} grounds planner supervision in measured video outcomes (Section~\ref{sec:pairsft}). It labels each request family with a default path whose videos beat direct generation on the same requests and seeds, and trains the planner with a masked token loss. With these paired outcome labels the planner reaches a causal chain score of 0.33, against 0.20 with phrasing labels (Table~\ref{tab:abl_planner}). Algorithm~\ref{alg:B3_pairsft} summarizes the procedure and Table~\ref{tab:B3_hparams} lists the training settings for the LoRA adapter, learning rate, batch size, and schedule.

\paragraph{From Family Paths to Records.}
\sftname{} uses paired video outcomes to select a default path for each request family. The record builder combines that path with each request's specification and caption, subject to per request rules for contact, solver applicability, and camera motion, which is why one family can hold several routes and tools across the supervised records. The training set also includes tool use examples from recorded runs and synthetic tasks with verified tool outputs, yielding the single turn decisions, multitool decisions, and executed multitool trajectories of Table~\ref{tab:B2_composition}. Path effects are measured on LTX-2.5 with about 40 requests per family and two seeds. During training, the masked token loss applies to the planner's decision and action tokens, while tool responses serve only as context and receive no loss.

\begin{algorithm}[!htbp]
\caption{\sftname{} labels families by paired outcomes and trains the planner.}
\label{alg:B3_pairsft}
\small
\begin{algorithmic}[1]
\Require families $\{\mathcal{X}_f\}$, candidate paths $\mathcal{P}_f$, seeds, outcome score $Y$
\For{each family $f$}
  \For{each candidate $p=(\mathbf{r},\kappa)\in\mathcal{P}_f$}
    \State run \harnessname{} on $p$ and direct generation for every $x\in\mathcal{X}_f$ with shared seeds
    \State $\delta_x(p)\gets Y(v_p(x))-Y(v_{\mathrm{dir}}(x))$,\ \ $\Delta_f(p)\gets\mathrm{mean}_x\,\delta_x(p)$
    \State $\mathrm{adm}(p)\gets$ at least 15 paired requests and paired 95\% interval of $\Delta_f(p)$ shows no degradation
  \EndFor
  \State $p^\star_f\gets\arg\max\{\Delta_f(p): \mathrm{adm}(p),\ \Delta_f(p)>0\}$, or the empty route with the planner caption if the set is empty
\EndFor
\State serialize $p^\star_f$ with each request's specification and caption under the per request rules into $(x,y,m)$
\State add the tool use examples from recorded runs and synthetic tasks to the training records
\State train $\pi_\theta$ on $\mathcal{L}_{\mathrm{SFT}}$ with the mask $m$ over planner decision and action tokens
\end{algorithmic}
\end{algorithm}

\begin{table}[!htbp]
\centering
\caption{\textbf{\sftname{} trains a LoRA adapter on Qwen3-VL-8B-Instruct over 91,994 masked planner records.} Training settings for the \sftname{} stage, updating only the planner LoRA weights under the masked token loss while the coder stays fixed.}
\label{tab:B3_hparams}
\footnotesize
\begin{tabular}{ll}
\toprule
\textbf{Setting} & \textbf{Value} \\
\midrule
Base model & Qwen3-VL-8B-Instruct \\
Adapter & LoRA, rank 64, $\alpha$ 128, dropout 0 \\
Adapted matrices & 7 projection matrices \\
Learning rate & $2\times10^{-4}$, cosine schedule, warmup 0.03 \\
Epochs & 3 \\
Global batch & 64 \\
Updates & 4,314 \\
Training records & 91,994 \\
Seed & 20261005 \\
GPUs & 32 A100 \\
Loss & masked token negative log likelihood over planner tokens \\
\bottomrule
\end{tabular}
\end{table}

\subsection{\rlname{}}
\label{app:lazyrl}
\rlname{} refines the \sftname{} planner with a paired preference loss (Section~\ref{sec:lazyrl}), lifting causal chain score from 0.22 to 0.33 at 33 GPU hours per step (Table~\ref{tab:abl_rl}). For each of 64 requests per step, \rlname{} draws eight plans $d_1,\ldots,d_8$ from $\pi_\theta(\cdot\mid x)$ with $d_1$ greedy, verifies all eight eagerly, and submits $d_1$ and one sampled plan for rendering, a 1/4 share and a budget of 128 rollouts per step, with the settings in Table~\ref{tab:B4_hparams}. Qwen2.5-VL-7B-Instruct scores the end state, event order, realism, and cuts of each returned video for the lazy video reward $\rho_{\mathrm{vid}}$, and the returned video scores enter a later policy update as video pairs.

\paragraph{Eager Reward, Pairing Rule, and Preference Loss.}
The eager reward is $\rho_{\mathrm{now}}=w_{\mathrm{dec}}\rho_{\mathrm{dec}}+w_{\mathrm{sol}}\rho_{\mathrm{sol}}+w_{\mathrm{pair}}\rho_{\mathrm{pair}}$ with weights $w_{\mathrm{dec}}=1.0$, $w_{\mathrm{sol}}=0.5$, and $w_{\mathrm{pair}}=0.5$. Here $\rho_{\mathrm{dec}}$ checks that the decision parses into executable fields, routes, subtasks, specifications, and delivery modes, $\rho_{\mathrm{sol}}=\mathrm{chk}(\mathrm{Sim}(\sigma);\mathcal{V}_x)$ follows Eq.~\eqref{eq:chk} by simulating $\sigma$ without rendering in 0.5\,s per plan against the verifiable quantities $\mathcal{V}_x$, and $\rho_{\mathrm{pair}}=\Delta_f(\mathbf{r},\kappa)$ reads the family path effect from \sftname{}. Eager pairs compare the decisions of one request by $\rho_{\mathrm{now}}$, and video pairs compare its two rendered decisions by $\rho_{\mathrm{vid}}$. With $\pi_{\mathrm{ref}}$ the \sftname{} planner and $\varsigma$ the logistic function, the preference loss over the eager and video pairs of each step is
\begin{equation*}
\mathcal{L}_{\mathrm{RL}}=-\mathbb{E}\big[\log\varsigma\big(\ell(d^{+})-\ell(d^{-})\big)\big],\qquad
\ell(d)=\beta\log\frac{\pi_\theta(d\mid x)}{\pi_{\mathrm{ref}}(d\mid x)},
\end{equation*}
with scale $\beta=0.1$. The coder and generator stay frozen throughout training, and only the planner LoRA parameters $\theta$ are updated over the eager and video preference pairs at each step.

\begin{table}[!htbp]
\centering
\caption{\textbf{\rlname{} refines the \sftname{} planner with eight plans per request and a 1/4 lazy rendering share.} Table~\ref{tab:abl_rl} reports the GPU hour cost per step, while the coder and generator stay frozen throughout policy optimization.}
\label{tab:B4_hparams}
\footnotesize
\begin{tabular}{ll}
\toprule
\textbf{Setting} & \textbf{Value} \\
\midrule
Initialization and $\pi_{\mathrm{ref}}$ & \sftname{} planner \\
Plans per request & 8, including the greedy plan \\
Sampling & temperature 0.8, top $p$ 0.95, at most 1,536 new tokens \\
Requests per step & 64 \\
Lazy share & 1/4 of each request's eight plans, its greedy plan and one other sampled plan \\
Eager weights $(w_{\mathrm{dec}}, w_{\mathrm{sol}}, w_{\mathrm{pair}})$ & $1.0, 0.5, 0.5$ \\
Preference scale $\beta$ & $0.1$ \\
RL prompts & 11,005 (Table~\ref{tab:B2_composition}) \\
Planner & Qwen3-VL-8B-Instruct with LoRA, rank 64, $\alpha$ 128, \\
 & on the attention and MLP projections \\
Early steps & constant learning rate $2\times10^{-6}$, 4 epochs per step \\
Later steps & constant learning rate $10^{-5}$, 1 epoch per step \\
Samples per update & 16, on eight processes \\
\bottomrule
\end{tabular}
\end{table}

\paragraph{Rollout Cost.}
The five stage medians of a complete rollout sum to 474.6\,s (475\,s in Section~\ref{sec:lazyrl}) before judging: LTX-2.5 video generation takes 238.3\,s (50\%), GPT-5.6 program authoring 122.7\,s (26\%), caption reading and reference image 46.6\,s (10\%), execution and rendering 36.2\,s (8\%), and planner decision 30.8\,s (6\%). One rollout takes about 950 times as long as a 0.5\,s solver check, and eight rollouts take 63\,min against 4.0\,s for eight checks, the same ratio. The 1/4 lazy rendering share reaches a CCS of 0.33 at 33 GPU hours per step, against 0.36 at 112 GPU hours (3.4 times the cost) when all eight plans render (Table~\ref{tab:abl_rl}).

\section{\benchmarkname{} Details}
\label{app:dcb}

\paragraph{Causal Unit Rules.}
\benchmarkname{} decomposes each task graph into five types of causal units judged verified, broken, or unscoreable by deterministic rules applied to the answers of two judges (Section~\ref{sec:causal_judge}, Table~\ref{tab:supp_unit_rules}). For edge units, the delay window from A reaching B to B starting is $[-0.25, 0.6]$\,s for direct contact and $[-0.25, 1.5]$\,s for loss of support or a medium, while threshold crossings have no delay window. A unit is broken when both judges agree that any of its conditions fails, and unscoreable when no condition has an agreed failure and at least one lacks an agreed answer. Unscoreable units stay in the denominator of the causal chain score as unverified. The causal chain score (Eq.~\eqref{eq:pixelchain_score}) averages per video the share of verified units and then averages over videos, Depth reports the percentage of consecutive verified links counted from the first event, and Strict counts videos out of 84 with every unit verified and a correct final state.

\begin{table}[!htbp]
\centering
\caption{\textbf{Deterministic verification rules for each causal unit.} Conditions read agreed GPT-5.6 and Qwen3.8-27B answers. An agreed failure makes a unit broken, and a missing agreement without any agreed failure makes it unscoreable.}
\label{tab:supp_unit_rules}
\footnotesize
\renewcommand{\arraystretch}{1.1}
\begin{tabularx}{\linewidth}{@{}l>{\raggedright\arraybackslash}p{0.2\linewidth}>{\raggedright\arraybackslash}X@{}}
\toprule
\textbf{Unit} & \textbf{Created for} & \textbf{Verified when} \\
\midrule
Edge & each causal edge A to B & B moves with clear displacement, B starts after A with a 0.25\,s order tolerance, the correct cause is selected, the delay from A reaching B to B starting lies in the window of the handoff type, and A touches B when B starts \\
Merge & each event with several inputs & the input arrivals satisfy the trigger rule: all inputs, any input, or $k$ of $n$ inputs \\
Reach & the stopped chain of a twin & the object arrives and its upstream unit is verified \\
Forbidden & each forbidden event of a twin & the event is absent and its gating unit is verified \\
Pause & each paused process & the process stays still for at least 0.5\,s and resumes no earlier than its condition \\
\bottomrule
\end{tabularx}
\end{table}

\paragraph{Judge Protocol and Validity.}
Asked directly whether A caused B, judges answer yes almost regardless of the video. Under our scoring protocol (Section~\ref{sec:causal_judge}), judges instead answer only visible measurement questions over frames read at 8\,fps with burned in timestamps, and a deterministic program turns their answers into unit verdicts. GPT-5.6 and Qwen3.8-27B answer each question independently, three times in each of two phrasings, seeing only neutral descriptions of objects and events and never the generation prompt. For a choice, a judge pools its six answers and needs a strict majority. For a time, it takes the median of each phrasing and reports their mean when the two medians lie within 0.5 seconds. A verdict counts only when both judges agree. Of fourteen code rendering videos, ten start with a positive score, and reversing a clip lowers the causal chain score of eight of them while shuffling its four quarters lowers that of nine.

\section{Additional Results}
\label{app:results}

\subsection{Experimental Details}
\label{app:exp_details}
Table~\ref{tab:supp_models} lists the main models, checkpoints, and local sampling settings used across \methodname{} and evaluation, where the planner is the only trained component while every generator, coder, and judge stays frozen. Table~\ref{tab:supp_protocols} summarizes the evaluation protocol of each benchmark behind Table~\ref{tab:main_results}, using identical requests, seeds, clip lengths, and evaluators for every base generator and its \methodname{} counterpart.

\begin{table}[!htbp]
\centering
\caption{\textbf{Models, sources, and settings used by \methodname{} and its evaluation.} The planner is the only trained component. Every generator, the coder, and every judge stay frozen, and each generator runs at the listed local settings.}
\label{tab:supp_models}
\footnotesize
\setlength{\tabcolsep}{3pt}
\renewcommand{\arraystretch}{1.12}
\begin{tabularx}{\linewidth}{@{}>{\raggedright\arraybackslash}p{0.16\linewidth}>{\raggedright\arraybackslash}p{0.22\linewidth}>{\raggedright\arraybackslash}p{0.28\linewidth}>{\raggedright\arraybackslash}X@{}}
\toprule
\textbf{Role} & \textbf{Model} & \textbf{Source} & \textbf{Settings} \\
\midrule
\multicolumn{4}{@{}l}{\emph{\methodname{}}} \\
Planner & Qwen3-VL-8B-Instruct~\cite{qwen3vl} & official open weight release & LoRA~\cite{hu2022lora}, trained with \sftname{} and \rlname{} \\
Coder & GPT-5.6 & API, fixed for the default configuration & writes the programs of the assigned subtasks, coder calls unseeded \\
Reference image & Qwen-Image & official open weights with InstantX ControlNet Union (Canny) & drawn from a GPT-5.6 description of the static scene, ControlNet at 0.8 fixed on a five task pilot \\
\midrule
\multicolumn{4}{@{}l}{\emph{Frozen video generators}} \\
Generator & LTX-2.5 (LTX-2~\cite{hacohen2025ltx2}) & official Lightricks checkpoint, \url{https://huggingface.co/Lightricks/LTX-2.5} & local settings: 1280$\times$704, 24 fps \\
Generator & Wan2.1-VACE-1.3B~\cite{vace} & \url{https://huggingface.co/Wan-AI/Wan2.1-VACE-1.3B} & 81 frames at 16 fps \\
Generator & Wan2.1-VACE-14B~\cite{vace} & \url{https://huggingface.co/Wan-AI/Wan2.1-VACE-14B} & 81 frames at 16 fps \\
\midrule
\multicolumn{4}{@{}l}{\emph{Evaluators}} \\
Causal judges & GPT-5.6 and Qwen3.8-27B & API and locally served open weights & measurement questions on 8 fps timestamped frames, two phrasings with three samples each, a verdict counts only when both judges agree \\
VideoPhy-2~\cite{videophy2} & official AutoEval & official release & Joint passes when semantic adherence and physical commonsense reach at least 4 \\
PhyGenBench~\cite{phygenbench} & PhyGenEval (GPT-4o-0513 and open model branch) & official code, with its model calls adapted to our API access & released script composite: both branch scores rounded, summed, and floor divided by two per video \\
VBench-2.0~\cite{vbench2} & native evaluator & official release & Mechanics, Thermal (native dimension: Thermotics), and Material dimensions \\
\bottomrule
\end{tabularx}
\end{table}

\begin{figure}[!htbp]
\centering
\includegraphics[width=0.86\textwidth]{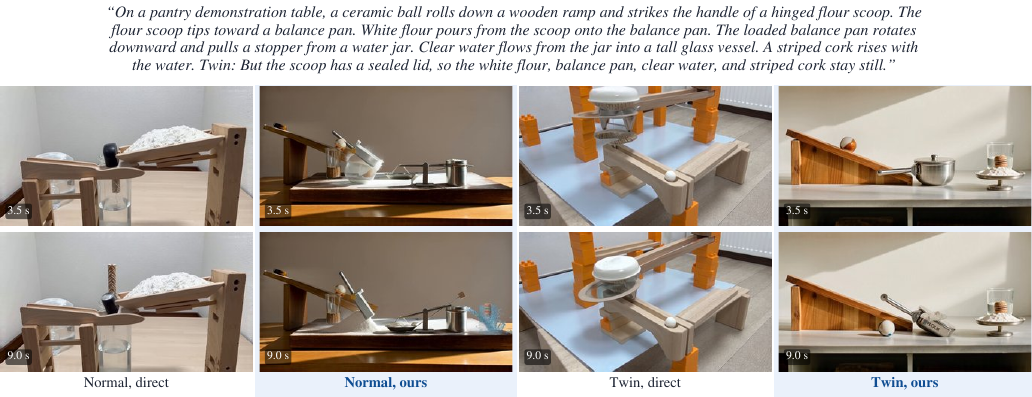}
\caption{\textbf{A normal chain and its counterfactual twin on \benchmarkname{}.} Changing a single condition in the twin must halt the downstream chain at the specified point. The normal and twin tasks each show direct LTX-2.5 and \methodname{} with seed 0 at 35\% and 90\% of the clip, and the request line gives the altered condition after ``Twin:''.}
\label{fig:case_twins}
\end{figure}
\begin{table}[!t]
\centering
\caption{\textbf{Evaluation protocol of each benchmark.} Every local row of a benchmark uses the same requests, seeds, clip lengths, and evaluator for the base generator and for \methodname{}, matching the protocols behind Table~\ref{tab:main_results}.}
\label{tab:supp_protocols}
\footnotesize
\setlength{\tabcolsep}{3pt}
\begin{tabular*}{\linewidth}{@{\extracolsep{\fill}}llll@{}}
\toprule
\textbf{Benchmark} & \textbf{Requests} & \textbf{Evaluator} & \textbf{Reported measures} \\
\midrule
VideoPhy-2~\cite{videophy2} & 590 test captions, 180 of them hard & Official AutoEval & Joint and Hard pass rates \\
PhyGenBench~\cite{phygenbench} & 160 prompts in four domains & PhyGenEval script & Domain scores and average \\
VBench-2.0~\cite{vbench2} & 157 native physics prompts & Native evaluator & Mechanics, Thermal, Material, average \\
\benchmarkname{} & 84 tasks in 42 counterfactual pairs & GPT-5.6 and Qwen3.8-27B & CCS, Depth, Strict, Realism \\
\bottomrule
\end{tabular*}
\end{table}

\paragraph{Baseline Settings.}
Each base generator and its \methodname{} version share requests, seeds, clip lengths, and evaluators, while external baselines run under their own native settings or the LTX-2.5 settings listed in Table~\ref{tab:supp_dcb_baseline_settings}. General video models run released weights at native settings, and LTX-Video-2B runs locally at 704 by 512 pixels, 50 steps, guidance 3.0, the official negative prompt, 24 frames per second, and the native task length. NEWTON~\cite{newton}, Code Video Model~\cite{codevideomodel}, PhyT2V~\cite{phyt2v}, and PhyEvolve~\cite{phyevolve} run on \benchmarkname{} with LTX-2.5, PhyGDPO~\cite{phygdpo} runs on Wan2.1-T2V-14B with its released LoRA, and CausalMotion~\cite{causalmotion} runs on LTX-Video 13B distilled, each under the settings of Table~\ref{tab:supp_dcb_baseline_settings}, which also lists the native resolution, clip length, code source, and inference details of each baseline run on \benchmarkname{}.

\begin{table}[!t]
\centering
\caption{\textbf{Baseline generation settings on \benchmarkname{}.} Code marks an official release, a reimplementation, or a baseline we built. In the model columns, \cmark{} means the row uses that model, \xmark{} means it uses a different one, and a dash means it uses none. Rows with \cmark{} under LTX-2.5 render at 1280$\times$704 and 24\,fps for 10.0\,s on 74 tasks and 5.0\,s on 10 tasks, and the other rows use the settings under Generation details. NEWTON runs with its official prompts and simulation tools, Code Video Model pairs its official program stage with LTX-2.5, PhyEvolve follows the prompt templates in its appendix, and keyframes come from Qwen-Image and Qwen-Image-Edit.}
\label{tab:supp_dcb_baseline_settings}
\footnotesize
\setlength{\tabcolsep}{4pt}
\renewcommand{\arraystretch}{1.1}
\begin{tabular*}{\linewidth}{@{\extracolsep{\fill}}llccl@{}}
\toprule
\textbf{Baseline} & \textbf{Code} & \shortstack{\textbf{GPT-5.6}\\\textbf{LLM}} & \shortstack{\textbf{LTX-2.5}\\\textbf{generator}} & \textbf{Generation details} \\
\midrule
CogVideoX-5B~\cite{cogvideox} & official & -- & \xmark & 720$\times$480, 49 frames at 8\,fps, 50 steps \\
HunyuanVideo~\cite{hunyuan} & official & -- & \xmark & 720$\times$1280, 129 frames, 50 steps \\
PhyGDPO~\cite{phygdpo} & official & -- & \xmark & Wan2.1-T2V-14B LoRA at step 1000, 832$\times$480, 15\,fps, 5.4\,s \\
CausalMotion~\cite{causalmotion} & official & \xmark & \xmark & LTX-Video 13B distilled, 720$\times$480, 30\,fps, 4.0\,s, keyframes \\
PhyT2V~\cite{phyt2v} & official & \cmark & \cmark & two refinement rounds after the first clip \\
NEWTON~\cite{newton} & official & \cmark & \cmark & keyframes, one baseline clip plus up to four candidates \\
Code Video Model~\cite{codevideomodel} & official & \cmark & \cmark & Qwen-Image-Edit first frame, proxy video for the first 4 of 8 steps \\
PhyEvolve~\cite{phyevolve} & reimpl. & \cmark & \cmark & scene prompt from its three agents \\
\midrule
Prompt rewriting & ours & \cmark & \cmark & GPT-5.6 rewrite that sees the task event graph \\
Reference image & ours & -- & \cmark & Qwen-Image first frame \\
Code rendering & ours & \cmark & -- & Blender program written by GPT-5.6, 832$\times$448, 24\,fps, 10.0\,s \\
\bottomrule
\end{tabular*}
\end{table}

\subsection{Extended \benchmarkname{} Analysis}
\label{app:dcb_analysis}
Complementing Table~\ref{tab:main_results} and Section~\ref{sec:exp_quant}, Table~\ref{tab:pixelchain_results} reports CCS, Depth, Strict, and Realism for physics aware and agentic baselines and for the LTX-2.5 controls on \benchmarkname{}, showing that \methodname{} pairs the causality of code rendering with the visual realism of generation. Table~\ref{tab:supp_twins} splits LTX-2.5 performance across the 42 normal tasks and 42 counterfactual twins, where each twin changes one condition to stop the chain at a specified point and keep every forbidden event absent. On the twins, \methodname{} reaches 0.32 CCS against 0.10 for direct generation and 0.15 for prompt rewriting with access to the event graph, and its paired CCS gain over direct generation across the 42 twins is 0.22 (95\% interval 0.09 to 0.34).

\begin{table}[!t]
\centering
\caption{\textbf{\methodname{} combines the causality of code with the realism of generation on \benchmarkname{}.} Both judges must agree on every verdict. CCS follows Section~\ref{sec:causal_judge}, Depth is the percentage of consecutive verified links from the first event, Strict counts the videos out of 84 with every unit verified and a correct final state, with half counts where two seeds are averaged, and Realism uses a 1 to 5 scale. Prompt rewriting gives GPT-5.6 the task event graph, and shaded rows mark \methodname{}.}
\label{tab:pixelchain_results}
\footnotesize
\setlength{\tabcolsep}{3pt}
\renewcommand{\arraystretch}{1.08}
\begin{tabular*}{\linewidth}{@{\extracolsep{\fill}}lcccc@{}}
\toprule
\textbf{Method} & \textbf{CCS $\uparrow$} & \textbf{Depth (\%) $\uparrow$} & \textbf{Strict $\uparrow$} & \textbf{Realism $\uparrow$} \\
\midrule
PhyGDPO~\cite{phygdpo} & 0.09 & 23.8 & 1/84 & 4.02 \\
PhyEvolve~\cite{phyevolve} & 0.15 & 33.1 & 2/84 & 4.58 \\
Code rendering & 0.28 & 45.8 & 5/84 & 2.01 \\
\midrule
LTX-2.5~\cite{hacohen2025ltx2} & 0.09 & 22.7 & 1.5/84 & 4.22 \\
\quad + reference image & 0.07 & 18.3 & 0/84 & 3.93 \\
\quad + prompt rewriting & 0.12 & 28.7 & 5/84 & 4.35 \\
\rowcolor{dcpanel}\quad + \methodname{} & 0.33 & 46.8 & 8.5/84 & 4.13 \\
\bottomrule
\end{tabular*}
\end{table}

\begin{table}[!t]
\centering
\caption{\textbf{\methodname{} raises CCS on both normal tasks and counterfactual twins.} Causal chain score across the 42 normal tasks and the 42 counterfactual twins, where a changed condition stops the chain and blocks forbidden events. Realism averages all 84 tasks on a 1 to 5 scale, and prompt rewriting gives GPT-5.6 the task event graph.}
\label{tab:dcb_breakdown}
\label{tab:supp_twins}
\footnotesize
\setlength{\tabcolsep}{3pt}
\renewcommand{\arraystretch}{1.08}
\begin{tabular*}{\linewidth}{@{\extracolsep{\fill}}lccc@{}}
\toprule
\textbf{Method} & \textbf{CCS on normal tasks $\uparrow$} & \textbf{CCS on twins $\uparrow$} & \textbf{Realism $\uparrow$} \\
\midrule
LTX-2.5~\cite{hacohen2025ltx2} & 0.08 & 0.10 & 4.22 \\
\quad + reference image & 0.04 & 0.11 & 3.93 \\
\quad + prompt rewriting & 0.09 & 0.15 & 4.35 \\
\rowcolor{dcpanel}\quad + \methodname{} & 0.35 & 0.32 & 4.13 \\
\bottomrule
\end{tabular*}
\end{table}

\paragraph{Survival of Verified Units and Reference Length.}
Over two seeds, \methodname{} preserves 62\% and 50\% of the 119 causal units verified by both judges in the checked render across 55 tasks (95\% intervals 52\% to 72\% and 37\% to 61\%), with at most 3\% turning broken, against 7\% to 12\% for direct generation and 11\% to 16\% for the planner caption only condition. With the plan and generator fixed, growing the reference video from 0.5 to 5.0 seconds raises CCS monotonically from 0.18 to 0.30, and the full reference reaches 0.33, while realism changes by less than 0.1 at every reference length across all 84 tasks on LTX-2.5.

\paragraph{Text Only Controls.}
Table~\ref{tab:supp_textonly} keeps the generator and replaces the reference video with text across all 84 \benchmarkname{} tasks. On LTX-2.5, a rewrite by GPT-5.6 with the task event graph raises CCS only from 0.09 to 0.12, against 0.33 for the full handoff of \methodname{}. On Wan2.1-VACE-1.3B, the same graph aware rewrite reaches 0.023 against 0.30 for \methodname{} on the same generator.

\begin{table}[!htbp]
\centering
\caption{\textbf{Text only controls compared with the full handoff of \methodname{} on two frozen generators.} Each block compares direct generation from the request text and prompt rewriting by GPT-5.6, which sees the task event graph, against the full handoff of \methodname{} (planner caption and visual controls) on all 84 \benchmarkname{} tasks.}
\label{tab:supp_textonly}
\footnotesize
\setlength{\tabcolsep}{3pt}
\renewcommand{\arraystretch}{1.08}
\begin{tabular*}{\linewidth}{@{\extracolsep{\fill}}llcc@{}}
\toprule
\textbf{Condition} & \textbf{Conditioning inputs} & \textbf{CCS $\uparrow$} & \textbf{Realism $\uparrow$} \\
\midrule
\multicolumn{4}{@{}l}{\emph{LTX-2.5~\cite{hacohen2025ltx2}}} \\
Direct generation & Request text & 0.09 & 4.22 \\
Prompt rewriting & Graph aware GPT-5.6 text rewrite & 0.12 & 4.35 \\
\rowcolor{dcpanel}\methodname{} & Planner caption and selected visual controls & 0.33 & 4.13 \\
\midrule
\multicolumn{4}{@{}l}{\emph{Wan2.1-VACE-1.3B~\cite{vace}}} \\
Direct generation & Request text & 0.02 & 3.30 \\
Prompt rewriting & Graph aware GPT-5.6 text rewrite & 0.023 & 3.63 \\
\rowcolor{dcpanel}\methodname{} & Planner caption and selected visual controls & 0.30 & 4.05 \\
\bottomrule
\end{tabular*}
\end{table}

\paragraph{Coder and Harness Ablation.}
Table~\ref{tab:supp_harness_coder} lists the execution rates, reference CCS values, and 95\% bootstrap intervals behind Figure~\ref{fig:dcb_analysis}(c) and (d), confirming that \harnessname{} holds every coder between 86\% and 90\% execution. At the same retry budget, GPT-5.4 execution rises from 36.0\% with Retry to 86.9\% with Full, and GPT-5.6 execution rises from 68.0\% with Retry to 89.6\% with the Full harness.

\begin{table}[!htbp]
\centering
\caption{\textbf{Harness ablation values behind Figure~\ref{fig:dcb_analysis}(c) and (d).} With planner decisions fixed on \benchmarkname{}, Exec is the share of 74 code decisions whose program runs, and Ref.\ is the causal chain score of the computed reference over those 74 decisions (mean and 95\% bootstrap interval across three draws). None runs the first program unchecked, Retry rewrites failed programs under the same budget without checks, and Full runs every check of \harnessname{}.}
\label{tab:supp_harness_coder}
\footnotesize
\setlength{\tabcolsep}{3pt}
\renewcommand{\arraystretch}{1.12}
\begin{tabular*}{\linewidth}{@{\extracolsep{\fill}}llcccc@{}}
\toprule
\textbf{Measure} & \textbf{Harness} & \textbf{GPT-5.6} & \textbf{Claude Sonnet 5.5} & \textbf{GPT-5.4} & \textbf{Claude Haiku 5.5} \\
\midrule
Exec (\%) $\uparrow$ & None & 18.9 [12.2, 26.1] & 84.7 [76.6, 91.9] & 15.3 [9.0, 22.1] & 79.3 [70.7, 86.9] \\
 & Retry & 68.0 [59.5, 76.6] & 87.4 [79.7, 94.1] & 36.0 [27.9, 44.6] & 82.0 [73.4, 89.6] \\
\rowcolor{dcpanel} & Full & 89.6 [82.9, 95.5] & 89.2 [82.0, 95.5] & 86.9 [79.3, 93.7] & 86.0 [78.4, 92.8] \\
\midrule
Ref.\ CCS $\uparrow$ & None & 0.03 [0.01, 0.05] & 0.19 [0.14, 0.25] & 0.02 [0.01, 0.05] & 0.19 [0.12, 0.26] \\
 & Retry & 0.17 [0.13, 0.22] & 0.19 [0.13, 0.25] & 0.06 [0.02, 0.09] & 0.19 [0.13, 0.26] \\
\rowcolor{dcpanel} & Full & 0.28 [0.23, 0.34] & 0.20 [0.14, 0.27] & 0.16 [0.11, 0.23] & 0.31 [0.25, 0.38] \\
\bottomrule
\end{tabular*}
\end{table}

\FloatBarrier
\section{Qualitative Results on \benchmarkname{}}
\label{app:qual}
\begin{figure}[!htbp]
\centering
\includegraphics[width=0.88\textwidth]{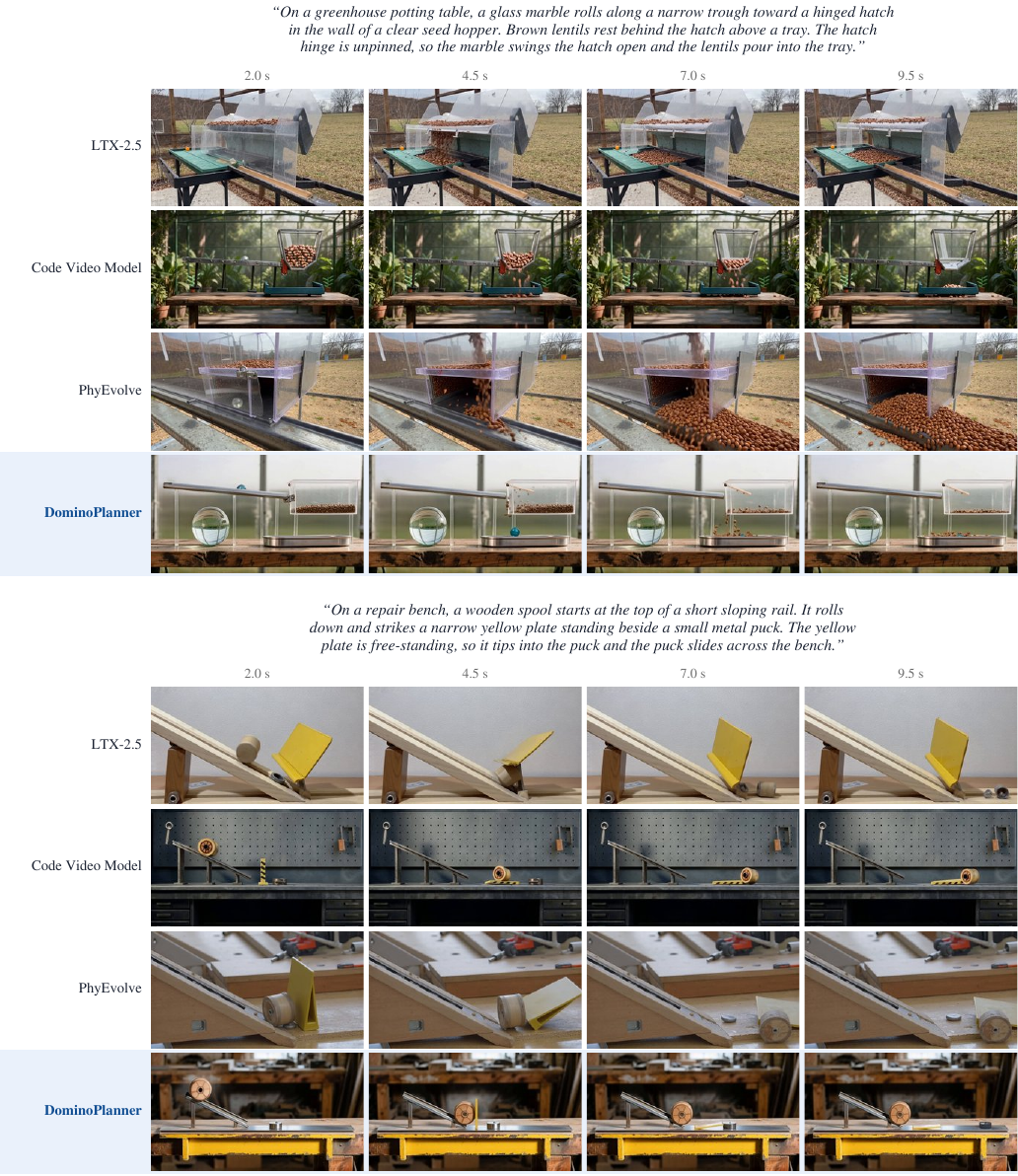}
\caption{\textbf{Two serial chain tasks on \benchmarkname{}.} The two tasks come in fixed hash order and are rendered with LTX-2.5 at seed 0, with frames at 20\%, 45\%, 70\%, and 95\% of each clip. \methodname{} preserves both sequential handoffs, letting the marble open the hatch before the lentils pour and the spool tip the plate before the puck moves.}
\label{fig:case_serial}
\end{figure}

To illustrate how the aggregate scores in Table~\ref{tab:main_results} and Figure~\ref{fig:dcb_analysis} appear in individual clips, Figures~\ref{fig:case_generators}, \ref{fig:case_twins}, and \ref{fig:case_serial} compare direct generation and \methodname{} across three frozen video generators, counterfactual twins, and serial chains, and the serial chain comparison also includes Code Video Model and PhyEvolve. Tasks follow a fixed hash order, and frames come from matched clip fractions labeled in seconds or as clip percentages.

\end{document}